\documentclass[10pt,twocolumn,letterpaper]{article}

\usepackage{cvpr}              
\definecolor{cvprblue}{rgb}{0.21,0.49,0.74}
\usepackage[pagebackref,breaklinks,colorlinks,allcolors=cvprblue]{hyperref}

\usepackage{cuted}    
\usepackage{caption}
\usepackage{capt-of}
\usepackage{enumitem}
\usepackage{graphicx}
\usepackage{booktabs}       
\usepackage{tabularx}       
\usepackage{makecell}       
\usepackage{multirow}       
\usepackage{colortbl}       
\usepackage{xcolor}         
\usepackage{pifont}         
\usepackage{amsmath}
\usepackage{adjustbox}
\usepackage{xspace}

\usepackage{amsmath,amsfonts,bm}

\def\eqref#1{equation~\ref{#1}}

\def\1{\bm{1}}

\def\vh{{\bm{h}}}

\def\mE{{\bm{E}}}

\def\mI{{\bm{I}}}

\def\mP{{\bm{P}}}

\def\mV{{\bm{V}}}

\def\mZ{{\bm{Z}}}

\DeclareMathAlphabet{\mathsfit}{\encodingdefault}{\sfdefault}{m}{sl}
\SetMathAlphabet{\mathsfit}{bold}{\encodingdefault}{\sfdefault}{bx}{n}

\def\sS{{\mathbb{S}}}

\usepackage{hyperref}
\usepackage{url}
\definecolor{topfirst}{HTML}{99D194}   
\definecolor{topsecond}{HTML}{BBE0B8}  
\definecolor{topthird}{HTML}{DDF0DB}   
\providecommand{\cfirst}[1]{\colorbox{topfirst}{\textbf{#1}}}
\providecommand{\csecond}[1]{\colorbox{topsecond}{\underline{#1}}}
\providecommand{\cthird}[1]{\colorbox{topthird}{#1}}
\providecommand{\tbd}{\textcolor{gray}{--}}
\providecommand{\hstack}[1]{{\renewcommand{\arraystretch}{1}\begin{tabular}[c]{@{}c@{}}#1\end{tabular}}}  
\providecommand{\dlt}[1]{\makebox[2.1em][l]{\,\scriptsize\textcolor{black!55}{#1}}}    
\providecommand{\dltbox}{\makebox[2.1em]{}}                                            
\providecommand{\nas}{\tbd\dltbox}                                                     
\providecommand{\tpct}[1]{\makebox[2.1em][l]{\,\scriptsize\textcolor{black!55}{#1\%}}} 

\newcommand{\tx}[1]{\,{\color{gray}\scriptsize#1$\times$}} 
\definecolor{hblanblue}{HTML}{4F6FBF}
\definecolor{lavender}{HTML}{4E508C}
\definecolor{black}{HTML}{000000}
\definecolor{sagegreen}{HTML}{447A3E}
\definecolor{lightorange}{HTML}{DF9A55}
\definecolor{cmfpPurple}{HTML}{9B4FBC}

\def\confName{CVPR}
\def\confYear{2027}

\newcommand{\cmark}{\textcolor{green!60!black}{\ding{51}}}
\newcommand{\xmark}{\textcolor{red}{\ding{55}}}

\newcommand{\model}{{\color{lavender} EventBridgeVLM}\xspace}

\title{\model: Always-On Events, On-Demand RGB \\ for Efficient Video-Language Understanding}

\author{Hongbo Lan\\
University of Pittsburgh\\
{\tt\small hol101@pitt.edu}
\and
Junbo Li\\
University of Pittsburgh\\
{\tt\small junbo.li@pitt.edu}
\and
Jiaying Du \\
University of Georgia\\
{\tt\small jd04294@uga.edu}
\and
Zhenlin An \\
University of Georgia\\
{\tt\small zhenlin.an@uga.edu }
\and
Minghan Li \thanks{Co-corresponding authors.}\\
Colorado School of Mines\\
{\tt\small minghan.li@mines.edu}
\and
Longfei Shangguan \footnotemark[1] \\
University of Pittsburgh\\
{\tt\small longfei@pitt.edu}
}

\begin{document}
\maketitle
\begin{strip}
    \centering
    \vspace{-1.5cm}
    \includegraphics[width=\linewidth]{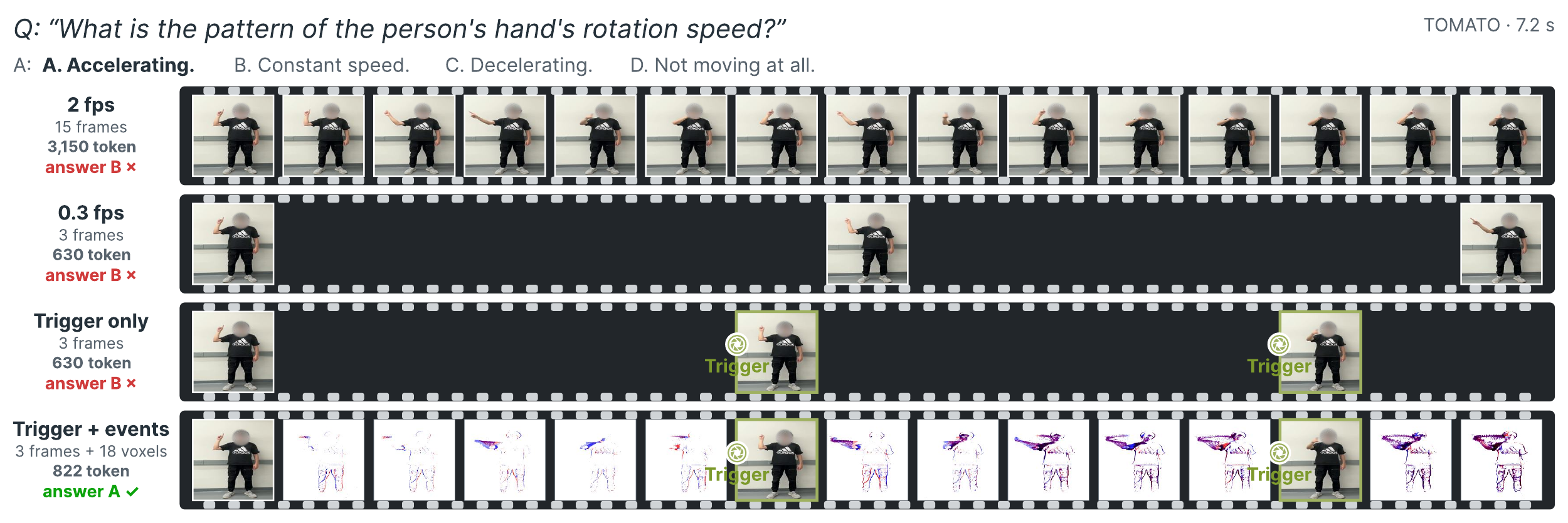}
    \vspace{-7mm}
    \captionof{figure}{\textbf{\textbf{Always-on events, on-demand RGB acquisition.}}
    \model\ (bottom row) uses continuous event sensing to trigger RGB capture only when needed, while preserving inter-frame dynamics through compact event tokens.
    In this example, RGB-only sampling (first three rows) fails even at 2 fps. Adding events to the triggered keyframes explicitly reveals the accelerating motion through longer trajectories within each voxel, enabling the correct answer with just 822 visual tokens, 74\% fewer than the 2 fps RGB baseline (top row).}
    \label{fig:qualitative}
\end{strip}

\begin{abstract}
Future personal agents will rely on battery-powered edge devices to capture visual input and on vision-language models (VLMs) to interpret these visual signals. Most methods for improving video-VLM efficiency reduce the visual tokens the VLM processes after RGB capture. 
However, the edge device still keeps capturing and encoding redundant frames that the VLM never uses, resulting in significant computation and energy waste. We introduce \model, a novel VLM paradigm that keeps a low-power event camera active and uses its stream both to decide when to capture RGB frames and to represent the motion between them. 
\model adopts a lightweight event encoder to track visual changes since the last RGB frame and trigger a new capture when the accumulated change signals one. Upon each trigger, it compresses the events recorded since the previous capture into compact tokens, further interleaves these event tokens with the RGB tokens in temporal order and feed them to the VLM for online inference. 
Across six video QA benchmarks, \model\ achieves comparable accuracy (53.7\% vs.\ 54.2\%) at only 0.3 FPS using 24\% of the visual tokens of a 2 FPS RGB baseline, while outperforming a 1 FPS baseline on all temporal benchmarks with less than half the tokens. It also transfers to real-world GenX320--RGB data without fine-tuning, with only a 0.7\% sim-to-real gap, demonstrating the potential for low-power, always-on visual perception.
\textbf{Source code and dataset will be released}.

\end{abstract}
    
\section{{Introduction}}
\label{sec:introduction}

Vision-language models (VLMs) have demonstrated remarkable capabilities in video understanding, visual question answering, temporal localization, and embodied perception~\cite{videounderstandingsurvey,2023videochat,damonlpsg2023videollama,Maaz2023VideoChatGPT,li2024llava,damonlpsg2025videollama3}. However, extending these models from short, pre-recorded video clips to continuous visual perception on battery-powered edge devices such as smart glasses remains prohibitively expensive. In this setup, an edge device has to continuously capture, encode, and process all captured RGB frames even when the scene is static or contains little task-relevant information. Moreover, visual tokens also accumulate over time, increasing the cost of VLM inference~\cite{song2023moviechat,zhang2024longva,longvlm,longvu}. 

Most existing methods for improving video-VLM efficiency operate {\it after RGB capture}. 
For instance, compact visual encoders and token compression reduce the number of visual tokens over RGB frames~\cite{vasu2025fastvlm,li2024llamavid,llavamini,fu2024framefusion,Xing2024PyramidDropAY,zhang2024sparsevlm,adaretake,dycoke}.
Adaptive frame selection, on the other hand, limits which frames reach the VLM based on visual variation, semantic importance, or language queries~\cite{buch2025flexible,flexselect}. Compressed-domain methods further use keyframes, motion vectors, and residuals to avoid fully decoding every frame~\cite{wu2018coviar,dmcnet,Chen2021MMViTMV,biswas2025towards}. 
These methods reduce downstream computation by encoding frames more efficiently, sending fewer frames to the VLM, or avoiding full decoding of compressed video. Nevertheless, as long as the camera continues to capture RGB frames at the same rate, the device still incurs significant energy cost of continuous capture and encoding.
 
{\it We thus argue that improving video-VLM efficiency should begin at the sensing stage, with RGB frames acquired on demand.}

Our basic idea is to use an ultra-low-power sensor to continuously monitor changes in the scene and acquire RGB frames on demand. Event cameras are well suited to this role. Rather than measuring absolute light intensity at a fixed frame rate, an event camera asynchronously reports pixel-level brightness changes at sub-millisecond granularity and consumes orders of magnitude lower power than RGB cameras, while providing high temporal resolution. However, event streams do not directly preserve complete color, texture, or static appearance information, limiting their ability to independently support object recognition and semantic interpretation. Event and RGB cameras are therefore naturally complementary: \emph{RGB frames describe what is present in a scene, whereas events describe what changed, where it changed, and when the change occurred}.

\begin{figure*}
    \centering
    \vspace{-1mm}
    \includegraphics[width=0.95\linewidth]{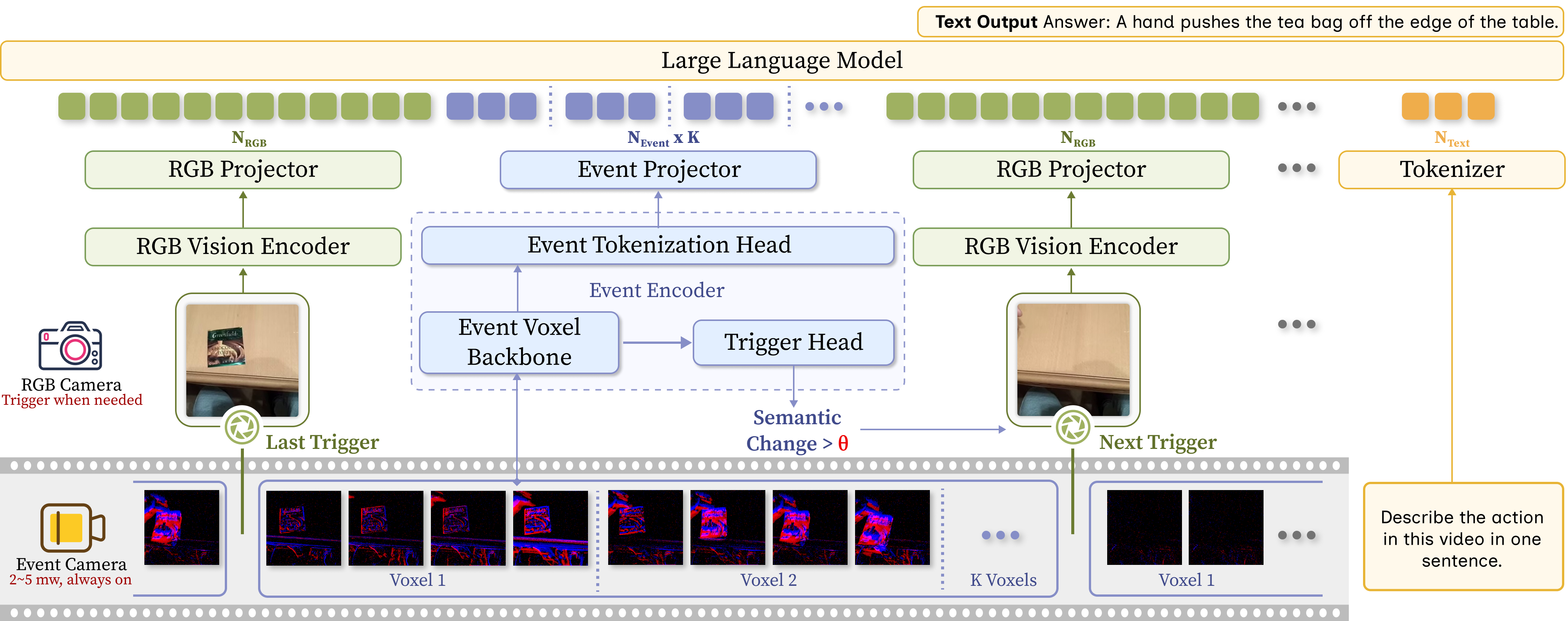}
    \vspace{-2mm}
    \caption{
    \textbf{\color{black} Overview of \model.} {\color{lavender} A dual-purpose event branch} uses continuous event sensing to determine \emph{when to acquire RGB} and \emph{what temporal information to preserve}. An event voxel backbone extracts features from short event voxels. A recurrent trigger head accumulates these features and requests a new RGB frame when visual change exceeds $\theta$, while the event tokenization head compresses each voxel into compact event tokens. {\color{sagegreen} The RGB branch} encodes triggered frames into semantic anchors. Interleaved RGB and event tokens are processed with {text tokens} by {\color{lightorange} the large language model (LLM)} for causal, streaming vision-language understanding.
    }
    \label{fig:system}
\end{figure*}

Motivated by this complementarity, in this paper we introduce {\model}, an event-driven framework for improving video-VLM efficiency. As shown in Fig.~\ref{fig:system}, at the core of \model is { a dual-purpose event branch} that jointly determines \textit{ {when to acquire RGB}} and \textit{{ what temporal information to preserve between acquisitions}}. 
Unlike RGB-only sampling and frame selection methods~\cite{buch2025flexible,flexselect}, this design causally adapts RGB acquisition to scene dynamics while retaining temporal information between sparse observations. 
A lightweight encoder accumulates visual changes since the last RGB observation. From this shared state, a learned trigger head requests a new RGB semantic anchor when the accumulated change is sufficiently informative, while a tokenization head compresses the intervening dynamics into a fixed number of event tokens. At each trigger,  {these event tokens} and  {the newly acquired RGB tokens} are emitted, and the recurrent state is reset, forming an interleaved sequence:
\begin{equation}
\label{eq:event_rgb_sequence}
\left[
{\color{sagegreen}\mathrm{RGB}_{0}},
{\color{lavender} \mathrm{Event}_{0\rightarrow 1}},
{\color{sagegreen} \mathrm{RGB}_{1}},
{\color{lavender} \mathrm{Event}_{1\rightarrow 2}},
{\color{sagegreen} \mathrm{RGB}_{2}},
\ldots
\right],
\end{equation}
which is passed to the language-model backbone for causal, online inference. Events thus serve as both a \emph{control signal} for RGB acquisition and a \emph{representation signal} for temporal dynamics, extending video-efficiency optimization to active sensor-level acquisition.

\vspace{-2mm}

\paragraph{Contributions.}
Our main contributions are:
\begin{itemize}[leftmargin=5pt]
    \item We propose an event-driven VLM framework that couples low-power asynchronous sensing with adaptive RGB acquisition, shifting video-efficiency optimization from post-hoc frame selection to active sensor-level decisions.

    \item We develop a dual-purpose event encoder into Video-VLMs that jointly controls RGB acquisition and compresses each event voxel into compact VLM-compatible tokens, complementing sparse RGB semantic anchors with inter-frame motion and temporal structure.

    \item Experiments across six video QA benchmarks demonstrate that \model\ achieves a superior accuracy--efficiency Pareto trade-off at ${\sim}0.3$~FPS RGB capture: it uses only $24\%$ of the visual tokens of a $2$~FPS RGB baseline while nearly matching its average accuracy, and surpasses $1$~FPS RGB across all temporal benchmarks at under half the token budget. Moreover, it transfers zero-shot to real-world GenX320--RGB recordings with only a $0.7\%$ (62.7\% vs.~62.0\%) sim-to-real gap, highlighting its potential for continuous, low-power video-language understanding on edge devices.
\end{itemize}
\section{{Related Work}}
\label{sec:related_work}

\textbf{Efficient Video-Language Models.}
Video-language models incur growing memory and computation costs as frame tokens accumulate. Existing methods improve efficiency through compact visual encoding~\cite{vasu2025fastvlm,li2024llamavid,llavamini}, spatiotemporal token compression~\cite{song2023moviechat,fu2024framefusion,Xing2024PyramidDropAY,zhang2024sparsevlm,adaretake,dycoke,longvu}, adaptive frame selection~\cite{buch2025flexible,flexselect}, or compressed-domain modeling~\cite{wu2018coviar,dmcnet,Chen2021MMViTMV,biswas2025towards}. These methods reduce downstream computation but generally operate after RGB acquisition, leaving continuous capture costs unaddressed.

While effective at reducing downstream inference cost, these approaches generally assume that the RGB stream has already been continuously captured and encoded. 
ColorTrigger~\cite{cai2026color} uses continuous grayscale sensing and a training-free CLIP-redundancy trigger for selective color capture. However, its 1\,fps grayscale frames still miss sub-second dynamics and remain susceptible to motion blur. In contrast, event sensing captures sub-second motion without blur, reduces privacy concerns during always-on operation, and can complement such frame-based semantic triggers for hierarchical triggering and representation. 

\noindent\textbf{Event-Based Video-Language Models.}

Recent models, including EventGPT~\cite{eventgpt2025} and EventVL~\cite{eventvl2025}, connect event representations to LLMs for captioning, question answering, and scene reasoning. LET-US~\cite{letus2025} and EventFlash~\cite{eventflash2026} further improve long-range or efficient event-stream understanding through temporal aggregation and token sparsification. These methods establish events as an effective visual input to language models, but primarily focus on understanding event streams themselves rather than coordinating event sensing with RGB acquisition.

\noindent\textbf{Joint RGB--Event Video-Language Models.}
Recent models combine RGB appearance with event-based motion cues to improve spatiotemporal grounding, adverse-condition perception, and embodied reasoning~\cite{llafea2025,talk2event2025,eventmllm2026,revlm2026,eventdrive2026}. EP-VLM~\cite{epvlm2025} is most closely related to our efficiency objective, using events to identify salient spatial regions and sparsify RGB tokens. However, these methods mainly use events to complement or spatially filter already acquired RGB observations. Our method instead assigns events a dual role: they determine \emph{when} a new RGB semantic anchor should be captured and encode \emph{what changes} between consecutive RGB observations. This produces a causal sequence of sparse RGB anchors and intervening motion tokens, enabling sensor-level efficiency and streaming VideoLMs inference.
\begin{figure*}[t]
    \centering
    \begin{subfigure}[t]{0.5\linewidth}
        \centering
        \includegraphics[width=0.95\linewidth]{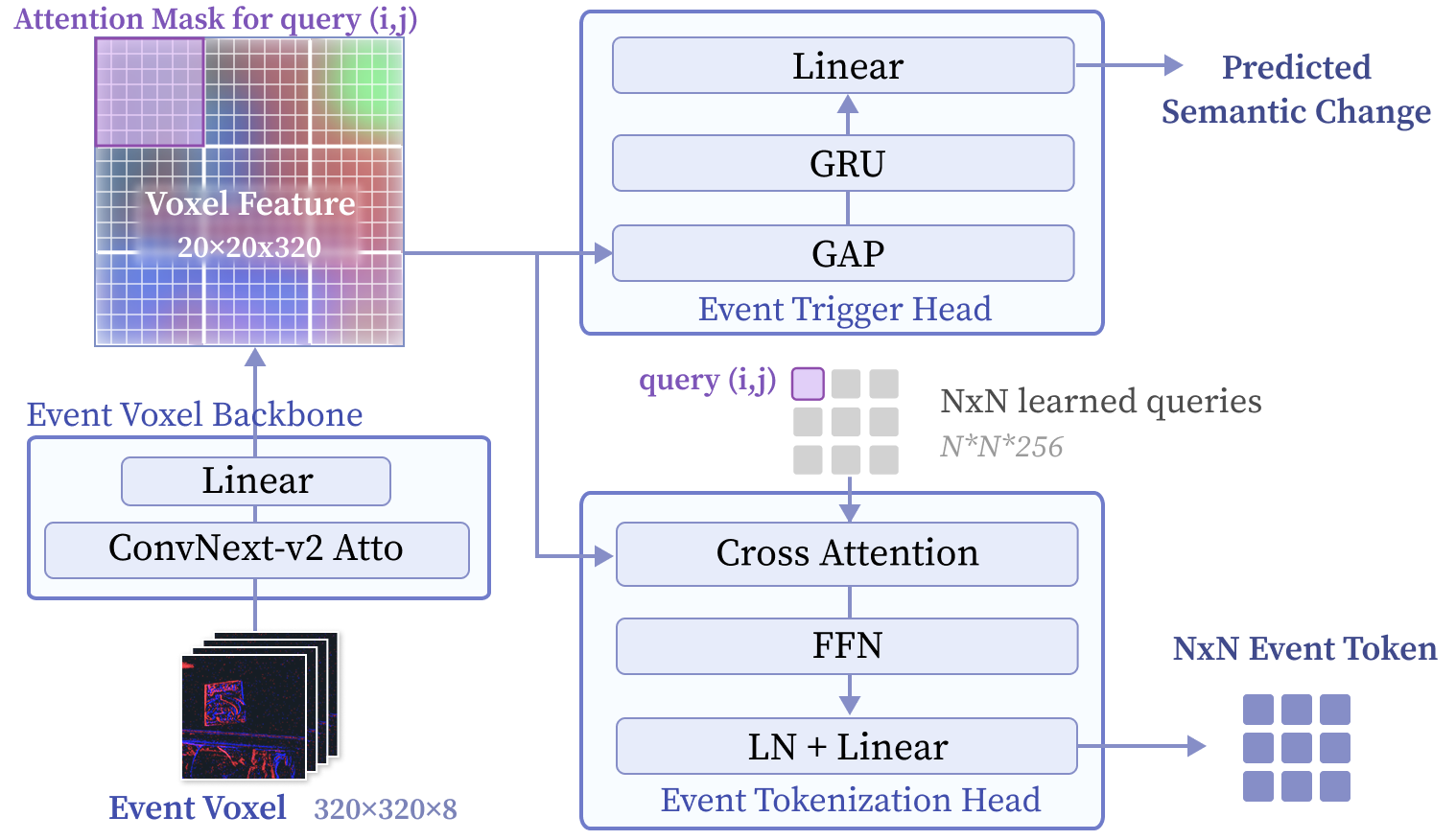}
        \caption{Event encoder network architecture}
        \label{fig:event_encoder_arch}
    \end{subfigure}
    \hfill
    \begin{subfigure}[t]{0.48\linewidth}
        \centering
        \includegraphics[width=\linewidth]{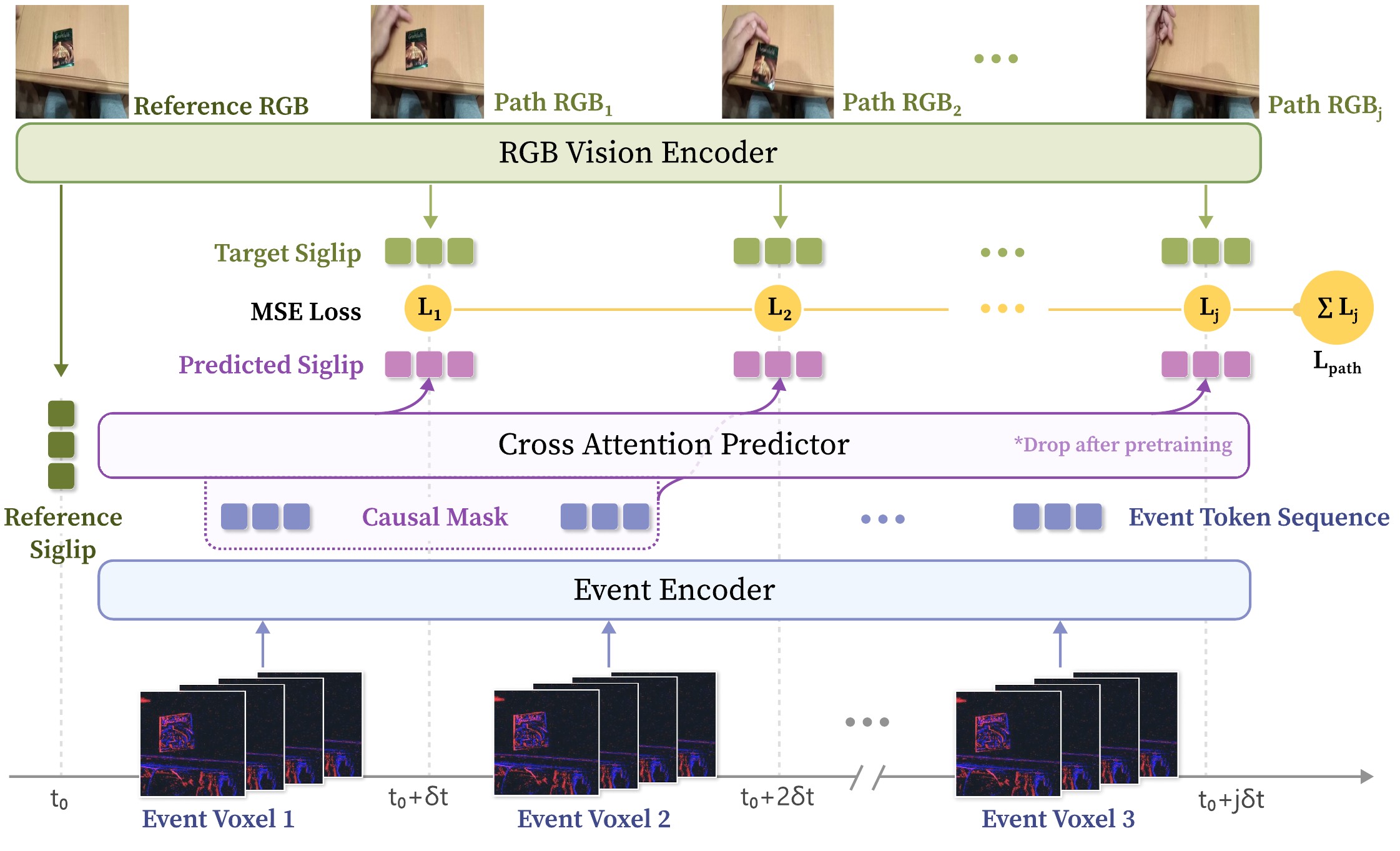}
        \caption{Event encoder pretraining with CMFP loss}
        \label{fig:CMFP_loss}
    \end{subfigure}
    \vspace{-2mm}
    \caption{\textbf{Event encoder architecture and pretraining.}
    (a)~A shared voxel backbone feeds a trigger head that decides when to acquire RGB, and a tokenization head that compresses each interval into a fixed-number event tokens.
    (b)~A cross-attention predictor, discarded after pretraining, aligns event tokens with the RGB feature space by predicting the SigLIP features of later RGB frames.}
    \label{fig:fig2}
    \vspace{-2mm}
\end{figure*} 

\section{\model}

Our framework exploits the complementary sensing properties of RGB and event cameras. 

Building upon a pretrained RGB-based VLM, we retain its {RGB vision branch} and {language model} while introducing {a lightweight event branch} for adaptive RGB acquisition and event-token generation.

\subsection{Overall Framework}
\label{sec:overall_framework}

Given a pair of RGB and event cameras, the system first acquires an RGB frame at time $r_0$. Subsequent RGB frames are acquired at adaptively selected trigger times $r_1,\ldots,r_J$. The resulting multimodal observation stream is
\begin{equation}
\sS
=
\left(
{\color{sagegreen} \mI_{r_0}},
{\color{lavender} \mE_{(r_0,r_1]}},
{\color{sagegreen} \mI_{r_1}},
\ldots,
{\color{lavender}\mE_{(r_{J-1},r_J]}},
{\color{sagegreen} \mI_{r_J}}
\right),
\label{eq:visual_stream}
\end{equation}
where $\mI_{r_j}\in\mathbb{R}^{H\times W\times 3}$ denotes the RGB frame
acquired at $r_j$, and
$
\mE_{(r_j,r_{j+1}]}
=
\left\{
(x,y,t,p)
\mid
r_j<t\leq r_{j+1}
\right\}
$
contains the events recorded between two consecutive RGB observations.
Here, $(x,y)$ is the pixel location, $t$ is the event timestamp, and
$p\!\in\!\{-1,+1\}$ denotes the event polarity. 

As shown in Fig.~\ref{fig:system}, our framework comprises three main components: {\color{black} a pretrained {RGB vision encoder}}, {\color{black} a dual-purpose {event encoder}}, and {\color{black} a {dual-modality language model}}. 
The RGB encoder extracts appearance and semantic features from adaptively acquired RGB frames. Meanwhile, an always-on event encoder processes short event windows (voxels): an event voxel backbone extracts features from each voxel, which an event tokenizer then compresses into a fixed number of event tokens. Concurrently, a recurrent trigger head continuously accumulates these voxel features, requesting a new RGB frame once the accumulated visual change exceeds a threshold or the interval reaches its maximum length, upon which the recurrent state is reset. The RGB and event representations are projected into the language-model embedding space and interleaved in causal order. The language model jointly processes the interleaved visual and text tokens, preserving sparse RGB tokens while incorporating event-based temporal information with a small event-token budget per interval.

\subsection{{ Event Encoder}}
\label{sec:event_encoder}

The event encoder is an always-on, lightweight front end that determines when a new RGB observation is needed and compresses the intervening visual
changes into compact event tokens. 
As shown in Fig. \ref{fig:event_encoder_arch},
it consists of a shared voxel backbone, a structured tokenization head, and a recurrent trigger head. 
For clarity, we focus on a single interval $(r_j,r_{j+1}]$, bounded by the previous and
current triggered RGB frames, $\mI_{r_j}$ and $\mI_{r_{j+1}}$, respectively, and omit the interval index $j$ from encoder variables below.

\vspace{-3mm}
\paragraph{\color{black} Event Voxel Backbone.}
We partition each RGB interval into temporal bins of duration $\tau=100\,\mathrm{ms}$. For each bin, we construct a two-channel histogram $\mathbf{H}\in\mathbb{R}^{H\times W\times 2}$ by counting positive and negative events at each pixel.
We group $m=4$ consecutive bins into an event voxel spanning $m\tau=400\,\mathrm{ms}$. The corresponding histograms are concatenated along the channel dimension and encoded by a lightweight ConvNeXt-Atto backbone
$f_{\mathrm{vox}}$~\cite{woo2023convnext}:
\begin{equation}
\mV_\ell =
f_{\mathrm{vox}}\left(
[\mathbf{H}_{(\ell-1)m+1},\ldots,\mathbf{H}_{\ell m}]_{\mathrm{ch}}
\right).
\label{eq:voxel_backbone}
\end{equation}
where $\mV_\ell\in\mathbb{R}^{H_f\times W_f\times C_f}$ is the $\ell$-th voxel feature. Each RGB interval, i.e. $(r_j,r_{j+1}]$, contains a variable number of voxels $L\!\leq\! 25$, determined by the below event-triggering mechanism, yielding a voxel feature sequence
$\{\mV_\ell\}_{\ell=1}^{L}$.

\vspace{-3mm}
\paragraph{\color{black} Event Tokenization Head.}
For voxel $\ell$, we adapt the channel dimension of $\mV_\ell$, flatten the spatial grid, and add a learnable 2D spatial positional encoding $\mP$:
$
\mV_\ell
=
\operatorname{Flatten}\!\left(f_{\mathrm{adp}}(\mV_\ell)\right) + \mP,
$
where $f_{\mathrm{adp}}$ maps $C_f$ to $D_{\mathrm{evt}}$ channels. 
After that, we introduce learnable event tokens $\mZ_\mathrm{evt}$ arranged on an $N_{\mathrm{evt}}\times N_{\mathrm{evt}}$ spatial grid for each voxel, which can be produced by below cross-attention layers:
\begin{equation}
\mZ_\mathrm{evt}
=
\operatorname{FFN}
\left(
\operatorname{CrossAttn}
\left(
\mZ_\mathrm{evt},\mV_\ell,\mV_\ell
\right)
\right)
.
\label{eq:event_tokenization}
\end{equation}
where internal residual connections and layer normalizations are omitted for clarity. We use $N_{\mathrm{evt}}=3$, yielding $9$ tokens per voxel and $9L$ tokens over each RGB interval. 
\vspace{-2mm}
\paragraph{\color{black} Event-Trigger-RGB 
Head.}
The trigger head predicts semantic visual changes relative to the initial RGB frame using accumulated event features. Specifically, a lightweight GRU~\cite{cho2014learning} aggregates voxel features over time, followed by a linear layer to predict the change magnitude:
\begin{equation}
\vh_\ell =
\operatorname{GRU}\left(
\operatorname{GAP}(\mV_\ell), \vh_{\ell-1}
\right),
\quad
\widehat{d}_\ell = f_{\mathrm{trig}}(\vh_\ell),
\label{eq:trigger_prediction}
\end{equation}
where $\operatorname{GAP}$ denotes global average pooling and $\vh_0=\mathbf{0}$ at the start of each RGB interval.
The prediction is supervised by the feature-space difference between the initial RGB frame and the current RGB frame, as detailed in Sec.~\ref{sec:training_objectives}.
At inference time, a budget-aware threshold determines
when to acquire a new RGB frame based on $\widehat{d}_\ell$.
The triggering policy is detailed in the Supplementary Material.

\subsection{Dual-Modality Vision-Language Model}
\label{sec:dual_modality_vlm}

Our VLM is built on LLaVA-Video~\cite{zhang2024llava} and jointly represents sparse RGB anchors and
the event dynamics between them. We retain the pretrained RGB vision tower $\operatorname{Enc}_{\mathrm{rgb}}$,
RGB projector $\operatorname{Proj}_{\mathrm{rgb}}$, and language model, and introduce an event projector $\operatorname{Proj}_{\mathrm{evt}}$ to map the event tokens $\mZ_\mathrm{evt}$ obtained from Eq.~\ref{eq:event_tokenization} into the language-model embedding space. To preserve the physical relationship between the two visual modalities, we further equip both RGB and event tokens with shared spatial and temporal coordinates. 

\vspace{-2mm}
\paragraph{Modality-Specific Vision Projectors.}
Let $D$ denote the language-model embedding dimension. We retain the
pretrained RGB encoder and projector from LLaVA-Video and introduce a
learnable event projector:
\begin{equation}
\begin{aligned}
{\color{black} \mZ_{\mathrm{rgb}}^{j}}
&=
{\color{black} \operatorname{Proj}_{\mathrm{rgb}}
\bigl(\operatorname{Enc}_{\mathrm{rgb}}(\mI_{r_j})\bigr)
\in\mathbb{R}^{N_{\mathrm{rgb}}^2\times D}},\\
{\color{black} \mZ_{\mathrm{evt}}^{j}}
&=
{\color{black} \operatorname{Proj}_{\mathrm{evt}}
\bigl(\operatorname{Enc}_{\mathrm{evt}}
(\mE_{(r_j,r_{j+1}]})\bigr)
\in\mathbb{R}^{N_\mathrm{evt}^2L\times D}},\\
\mZ_{\mathrm{vis}}
&=
[
{\color{black} \mZ_{\mathrm{rgb}}^{0}},
{\color{black} \mZ_{\mathrm{evt}}^{0}},
{\color{black} \mZ_{\mathrm{rgb}}^{1}},
{\color{black} \mZ_{\mathrm{evt}}^{1}},
\ldots,
{\color{black} \mZ_{\mathrm{evt}}^{J-1}},
{\color{black} \mZ_{\mathrm{rgb}}^{J}}
], \\
\mZ_\mathrm{out} &= \operatorname{LLM} ([\mZ_{\mathrm{vis}}, \mZ_{\mathrm{text}}])
\end{aligned}
\label{eq:multimodal_tokens}
\end{equation}
Here, $N_{\mathrm{rgb}}^2$ and $N_{\mathrm{evt}}^2L$ denote the RGB and event token counts per observation and interval, respectively. We use modality markers to distinguish RGB and event tokens and interleave the projected tokens in causal order. The resulting visual sequence is jointly processed with the text tokens $\mZ_{\mathrm{text}}$ by the language model. All other processing procedures follow the original LLaVA-Video architecture.

\subsection{Training Objectives}
\label{sec:training_objectives}

\textbf{Event-Trigger-RGB Prediction Loss.}
At each voxel endpoint $t_\ell$, the trigger head predicts a change score
$\widehat{d}_\ell$ from the accumulated event features in Eq.~\ref{eq:trigger_prediction}. To construct its supervision target, the frozen RGB vision encoder in LLaVa-Video extracts semantic tokens:
$
\mZ_{\mathrm{rgb}}^j
=
\operatorname{Enc}_{\mathrm{rgb}}(\mI_{r_j})
\in
\mathbb{R}^{N_\mathrm{rgb}\times N_\mathrm{rgb} \times D_{\mathrm{rgb}}}
.
$
We define the target change score as the mean squared feature difference
between the intermediate RGB frame at $t_\ell$ and the last triggered RGB frame at $r_j$:
\begin{equation}
d_\ell
=
\frac{
\left\|{\mZ_{\mathrm{rgb}}^{\ell}}
-{\mZ_{\mathrm{rgb}}^j}\right\|_F^2
}{
N_\mathrm{rgb}^2D_{\mathrm{rgb}}
},
\
\mathcal{L}_{\mathrm{trig}}
=
\frac{1}{L}
\sum_{\ell=1}^{L}
\left(\widehat{d}_\ell-d_\ell\right)^2.
\label{eq:trigger_supervision}
\end{equation}
Thus, $\widehat{d}_\ell \in \mathbb{R}$ is the event-based prediction in Eq.~\ref{eq:trigger_prediction}, whereas
$d_\ell \in \mathbb{R}$ is its RGB-derived training target. The intermediate RGB
frames $\mI_{t_\ell}$ are used only to construct this target during training
and are not required at inference time.

\textbf{Cross-Modal Feature Prediction (CMFP) Loss.}
\label{cmfp loss}
During pretraining in Fig. \ref{fig:CMFP_loss}, a lightweight cross-attention Transformer predictor $f_{\mathrm{CMFP}}$ uses the current RGB vision tokens $\mZ_\mathrm{rgb}^j$ at time $r_j$ and the subsequent event tokens $\mZ_{\mathrm{evt}}^j$ at interval $(r_j, r_{j+1}]$ to predict the next triggered RGB tokens: 
$
\widehat{\mZ}^{\ell}_\mathrm{rgb}
=
f_{\mathrm{CMFP}}\big(\mZ_\mathrm{rgb}^j,\mZ_{\mathrm{evt}}^{j,1:\ell}\big)
$,
where $\mZ_{\mathrm{evt}}^{j,1:\ell}$ denotes the event tokens of the first $\ell$ steps.
To emphasize regions undergoing visual changes, we assign each spatial token at step $\ell$ an event-aware weight
$
w_{\ell,p}
=
1+\alpha\,
\frac{n_{\ell,p}}{\tilde{n}_\ell},
\forall p \in \{1,\ldots,N_{\mathrm{rgb}}^2\},
$
where $t_\ell$ denotes the endpoint timestamp of the $\ell$-th step in $(r_j, r_{j+1}]$, $n_{\ell,p}$ is the number of cumulative events in $\mE_{(r_j,t_\ell]}$ falling inside the $p$-th patch, $\tilde{n}_\ell$ is the median of the event number across patches, and $\alpha\geq0$ controls the weighting strength. The final CMFP loss is
\begin{equation}
\mathcal{L}_{\mathrm{CMFP}}
=
\frac{1}{L}\sum_{\ell=1}^{L}
\frac{1}{N_{\mathrm{rgb}}^2}
\sum_{p=1}^{N_{\mathrm{rgb}}^2}
w_{\ell,p}
\left\|
{
\widehat{\mZ}^{\ell, p}_\mathrm{rgb}
}
-
{
\mZ^{\ell, p}_\mathrm{rgb}
}
\right\|_2^2.
\label{eq:event_prediction_loss}
\end{equation}
The frozen RGB encoder provides the alignment space, while the loss encourages
the event encoder to capture the visual changes required to predict the next
RGB representation. The predictor $f_{\mathrm{CMFP}}$ is discarded after pretraining.

\textbf{Vision-Language Modeling Loss.} We adopt the same training objective as LLaVA-Video.

\section{Experiments}
We compare \model\ with existing video VLMs and conduct ablations on event representations and RGB sampling, alongside token efficiency and sim-to-real evaluations. \emph{Further experimental details are provided in the Supplementary Material due to space constraints.}

\begin{table*}[t]
\centering
\small
\setlength{\tabcolsep}{2.5pt}
\setlength{\fboxsep}{1.0pt}
\renewcommand{\arraystretch}{1.0}
\caption{\textbf{Main comparison on temporal and general video QA benchmarks.} 
Part~I reports literature baselines alongside our primary base model reference (LLaVA-Video-7B~\cite{zhang2024llava}); Part~II compares an RGB-only control and our model trained on identical data across different input settings. 
\textbf{Tokens / sec:} average visual tokens per second of video. 
Gray subscripts denote accuracy deltas and relative token shares against the 2 fps RGB control. 
Shading ranks Part~II variants (\textbf{Tokens / sec} ordered lowest-first): \colorbox{topfirst}{\textbf{1st}}, \colorbox{topsecond}{\underline{2nd}}, \colorbox{topthird}{3rd}.}
\label{tab:main_experiment}
\vspace{-2mm}

\resizebox{\textwidth}{!}{%
\begin{tabular}{l l l cccc cc cc}
\toprule
 & & & \multicolumn{4}{c}{\textbf{Temporal Dynamics Bench}} & \multicolumn{2}{c}{\textbf{General QA Bench}} &\multicolumn{2}{c}{\textbf{Overall Trade-off}} \\
\cmidrule(lr){4-7} \cmidrule(lr){8-9} \cmidrule{10-11}
\textbf{Method} & \textbf{\hstack{Vision \\ Modality}} & \textbf{\hstack{RGB Sampling \\ (FPS)}} & \textbf{\hstack{Motion\\Bench~\cite{hong2025motionbench}}} & \textbf{\hstack{Temp\\Compass~\cite{liu2024tempcompass}}} & \textbf{\hstack{Time\\Blind~\cite{li2026timeblind}}} & \textbf{\hstack{TOMATO \\~\cite{shangguan2024tomatoassessingvisualtemporal}}} & \textbf{\hstack{Perception\\Test~\cite{patraucean2023perception}}} & \textbf{\hstack{NExT\\QA~\cite{xiao2021next}}} & \textbf{\hstack{Average \\ Acc.}} &\textbf{\hstack{Efficiency \\ (Tokens /\,sec)}} \\
\midrule
\multicolumn{10}{l}{\textit{\textbf{Part I: Comparison with Existing Video-LLM Baselines}}} \\
\midrule
\multicolumn{10}{l}{\textit{Proprietary models}} \\
GPT-5 \cite{openai2025gpt5}                 & RGB         & Interval (1 fps)                  & 58.8\dltbox & 80.4\dltbox & 46.3\dltbox & 53.0\dltbox & \nas & 86.3\dltbox & \nas & \nas \\
Gemini 3 Pro \cite{google2025gemini3pro}       & RGB         & Interval (1 fps)                  & 69.9\dltbox & 82.8\dltbox & 48.2\dltbox & 48.3\dltbox & \nas & 84.3\dltbox & \nas & \nas \\
Gemini 2.5 Pro \cite{comanici2025gemini}  & RGB         & Interval (1 fps)                  & 65.8\dltbox & 81.9\dltbox & 43.5\dltbox & 48.6\dltbox & 78.4\dltbox & 85.3\dltbox & \nas & \nas \\
Claude Sonnet 4.5 \cite{anthropic2025sonnet} & RGB      & Interval (1 fps)                  & \nas & 72.8\dltbox & 13.6\dltbox & 39.6\dltbox & \nas & 79.2\dltbox & \nas & \nas \\
\cmidrule(lr){1-11}
\multicolumn{10}{l}{\textit{Open-source models}} \\
Video-LLaVA \cite{lin2023video}             & RGB        & Uniform (8f)        & \nas & 45.6\dltbox & \nas & 23.6\dltbox & 44.3\dltbox & \nas & \nas & \nas \\
VideoLLaMA2-7B \cite{cheng2024videollama}   & RGB        & Uniform (16f)       & \nas & \nas & \nas & 18.5\dltbox & 51.4\dltbox & \nas & \nas & \nas \\
InternVL2-8B \cite{chen2024far}     & RGB        & --                  & \nas & 65.6\dltbox & \nas & 21.7\dltbox & 57.4\dltbox & \nas & \nas & \nas \\
VideoChat2-7B \cite{li2024mvbench}          & RGB        & Uniform (16f)       & \nas & 42.9\dltbox & \nas & \nas & 47.3\dltbox & 61.7\dltbox & \nas & \nas \\
IXC-2.5-7B \cite{internlmxcomposer2_5}      & RGB        & --                  & \nas & 61.3\dltbox & \nas & \nas & 34.4\dltbox & 71.0\dltbox & \nas & \nas \\
LLaVA-OV-7B \cite{li2024llava}              & RGB        & Uniform (32f)       & \nas & 64.8\dltbox & \nas & 25.5\dltbox & 57.1\dltbox & 79.4\dltbox & \nas & \nas \\
Apollo-7B \cite{apollo}                     & RGB        & --                  & \nas & 64.9\dltbox & \nas & \nas & 67.3\dltbox & \nas & \nas & \nas \\
CoPE-VideoLM \cite{sarkar2026cope}          & RGB+Codec  & Codec (1 fps)       & \nas & 68.9\dltbox & \nas & 28.3\dltbox & 70.3\dltbox & 82.1\dltbox & \nas & \nas \\

LLaVA-Video-7B\cite{zhang2024llava}                  & RGB        & Uniform (64f)       & 57.0\dltbox & 66.6\dltbox & 9.6\dltbox & 24.9\dltbox & 67.9\dltbox & 83.2\dltbox & \nas & \nas \\

\midrule
\multicolumn{10}{l}{\textit{\textbf{Part II: Our Framework (Modality \& Sampling Strategy Ablations)}}} \\
\midrule

\textit{RGB-Tuned Control}                  & RGB        & Interval (2 fps)    & \cfirst{58.8}\dlt{$\pm$0.0} & \csecond{68.2}\dlt{$\pm$0.0} & \csecond{15.0}\dlt{$\pm$0.0} & \csecond{33.2}\dlt{$\pm$0.0} & \cfirst{67.9}\dlt{$\pm$0.0} & \cfirst{81.9}\dlt{$\pm$0.0} & \cfirst{54.2}\dlt{$\pm$0.0} & 432\tpct{100} \\
\textit{RGB-Tuned Control}                  & RGB        & Interval (1 fps)    & \cthird{57.2}\dlt{$-$1.6} & \cthird{67.5}\dlt{$-$0.7} & \cthird{12.0}\dlt{$-$3.0} & \cthird{31.7}\dlt{$-$1.5} & \csecond{67.0}\dlt{$-$0.9} & \csecond{81.8}\dlt{$-$0.1} & \cthird{52.9}\dlt{$-$1.3} & 222\tpct{51} \\
\textit{RGB-Tuned Control}                  & RGB        & Interval (0.3 fps)  & 54.7\dlt{$-$4.1} & 63.0\dlt{$-$5.2} & 5.5\dlt{$-$9.5} & 28.2\dlt{$-$5.0} & 64.0\dlt{$-$3.9} & 80.4\dlt{$-$1.5} & 49.3\dlt{$-$4.9} & \cfirst{73}\tpct{17} \\
\cmidrule(lr){1-11}
Ours (\textit{Triggered RGB})               & RGB        & Adaptive (0.3 fps)  & 55.4\dlt{$-$3.4} & 65.5\dlt{$-$2.7} & 11.2\dlt{$-$3.8} & 27.7\dlt{$-$5.5} & 64.2\dlt{$-$3.7} & 80.7\dlt{$-$1.2} & 50.8\dlt{$-$3.4} & \csecond{78}\tpct{18} \\
\textbf{Ours (\textit{Event + RGB})}        & \textbf{RGB+Event} & \textbf{Adaptive (0.3 fps)} & \csecond{57.3}\dlt{$-$1.5} & \cfirst{68.9}\dlt{$+$0.7} & \cfirst{15.5}\dlt{$+$0.5} & \cfirst{33.4}\dlt{$+$0.2} & \cthird{66.2}\dlt{$-$1.7} & \cthird{80.8}\dlt{$-$1.1} & \csecond{53.7}\dlt{$-$0.5} & \cthird{105}\tpct{24} \\
\bottomrule
\end{tabular}%
}
\end{table*}

\subsection{Experiment Setups}
\label{sec:exp_setup}

\begin{figure*}
    \centering
    \includegraphics[width=1\linewidth]{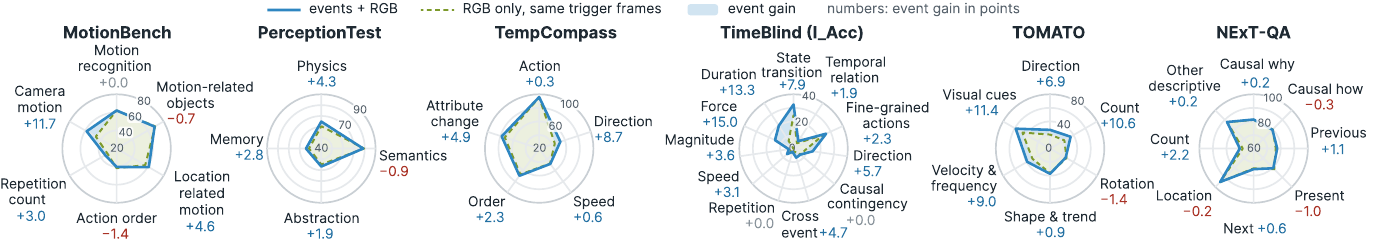}
    \vspace{-6mm}
    \caption{\textbf{Fine-grained category ablation at trigger 0.3\,fps.} Each radar plot compares \emph{Triggered RGB} alone (dashed green) with \emph{Event + RGB} (solid blue) on identical keyframes across benchmarks, where the blue shaded region and deltas indicate gains from adding event.}\vspace{-3mm}
    \label{fig:radar}
\end{figure*}

\vspace{-1mm}
\paragraph{Training Set.}
Training data is sampled from SSv2~\cite{goyal2017something}, CLEVRER~\cite{yi2019clevrer}, MotionBench training set~\cite{hong2025motionbench}, and LLaVA-Video-178K~\cite{zhang2024llava}. Due to the scarcity of paired RGB-event datasets suitable for VLM training, we use v2e~\cite{hu-v2e-2021} to simulate event streams from these videos, with simulation parameters calibrated to the hardware characteristics of the GenX320 event camera{~\cite{prophesee_genx320}}. To assess the sim-to-real gap, we additionally collect real-world data using a GenX320 event camera synchronized with an RGB camera OV3660{~\cite{ov3660_datasheet}}. We evaluate the model on this data in Sec.~\ref{sim-2-real} and plan to release the dataset.

\vspace{-3mm}
\paragraph{Implementation.}
We adopt a three-stage training strategy to integrate event representations into \model.
In stage 1, we pretrain the voxel backbone and event tokenization head, using the CMFP loss (Sec.~\ref{cmfp loss}) to predict SigLIP features of sampled RGB frames conditioned on an initial reference frame and subsequent event tokens. This enables temporal semantic modeling and aligns event representations with the SigLIP feature space.
In stage 2, we train a randomly initialized event projector with the same architecture as the RGB projector to align event tokens with the LLM embedding space for multimodal understanding.
In stage 3, we jointly finetune the event token head, event projector, and LLM, while freezing the RGB vision tower, RGB projector, and event backbone to preserve the feature distribution used by the event trigger head.

\vspace{-3mm}
\paragraph{Benchmark Datasets and Baseline Models.}
We evaluate \model on four temporal and motion benchmarks, including MotionBench~\cite{hong2025motionbench}, TempCompass~\cite{liu2024tempcompass}, TimeBlind~\cite{li2026timeblind}, and TOMATO~\cite{shangguan2024tomatoassessingvisualtemporal} and two general video QA benchmarks PerceptionTest validation~\cite{patraucean2023perception} and NExT-QA~\cite{xiao2021next}). Table~\ref{tab:main_experiment} compares \model with proprietary and open-source Video-LLMs, including the codec-aware CoPE-VideoLM~\cite{sarkar2026cope} and our primary backbone reference, LLaVA-Video-7B~\cite{zhang2024llava}.

\subsection{Main Results}
\label{sec:main_results}

\vspace{-1mm}
\paragraph{Evaluation Setup and Efficiency Metric.}

Table~\ref{tab:main_experiment} presents literature-reported Video-LLM comparisons (Part~I) and controlled evaluations using answer-likelihood scoring (Part~II, I\_Acc for TimeBlind). For fair comparison, Part~II trains an RGB-Tuned Control and our \model\ from LLaVA-Video-7B on identical data. We evaluate $2$\,fps, $1$\,fps and $0.3$\,fps under causal streaming constraints. Efficiency is measured by visual tokens per second of video (Tokens / sec), with $210$ tokens per RGB frame and $32.5$ Tokens / sec for events (including modality markers and line markers), relative to the $2$\,fps reference ($432$ Tokens / sec). The last two columns report the average accuracy across all six benchmarks and the corresponding visual token efficiency (Tokens / sec), respectively.

\vspace{-3mm}
\paragraph{Comparison with Existing Video VLMs.} Table~\ref{tab:main_experiment} (Part~I) positions \model\ among existing Video-LLMs under literature-reported evaluation protocols. Despite operating with sparse RGB observations, our framework achieves competitive performance across video understanding benchmarks, demonstrating the potential of event-augmented representations for efficient video-language understanding and temporal reasoning. Since evaluation protocols vary across methods, we further establish controlled comparisons in Part~II to isolate the contributions of RGB sampling. 
Note that our $1$\,fps RGB setting acts as a conservative full-color upper bound for $1$\,fps grayscale-triggered approaches like ColorTrigger~\cite{cai2026color}, which observe $1$\,fps grayscale frames with even sparser RGB captures.

\vspace{-4mm}
\paragraph{Sparse RGB Sampling Baselines.}

\begin{figure}
    \centering
    \includegraphics[width=\linewidth]{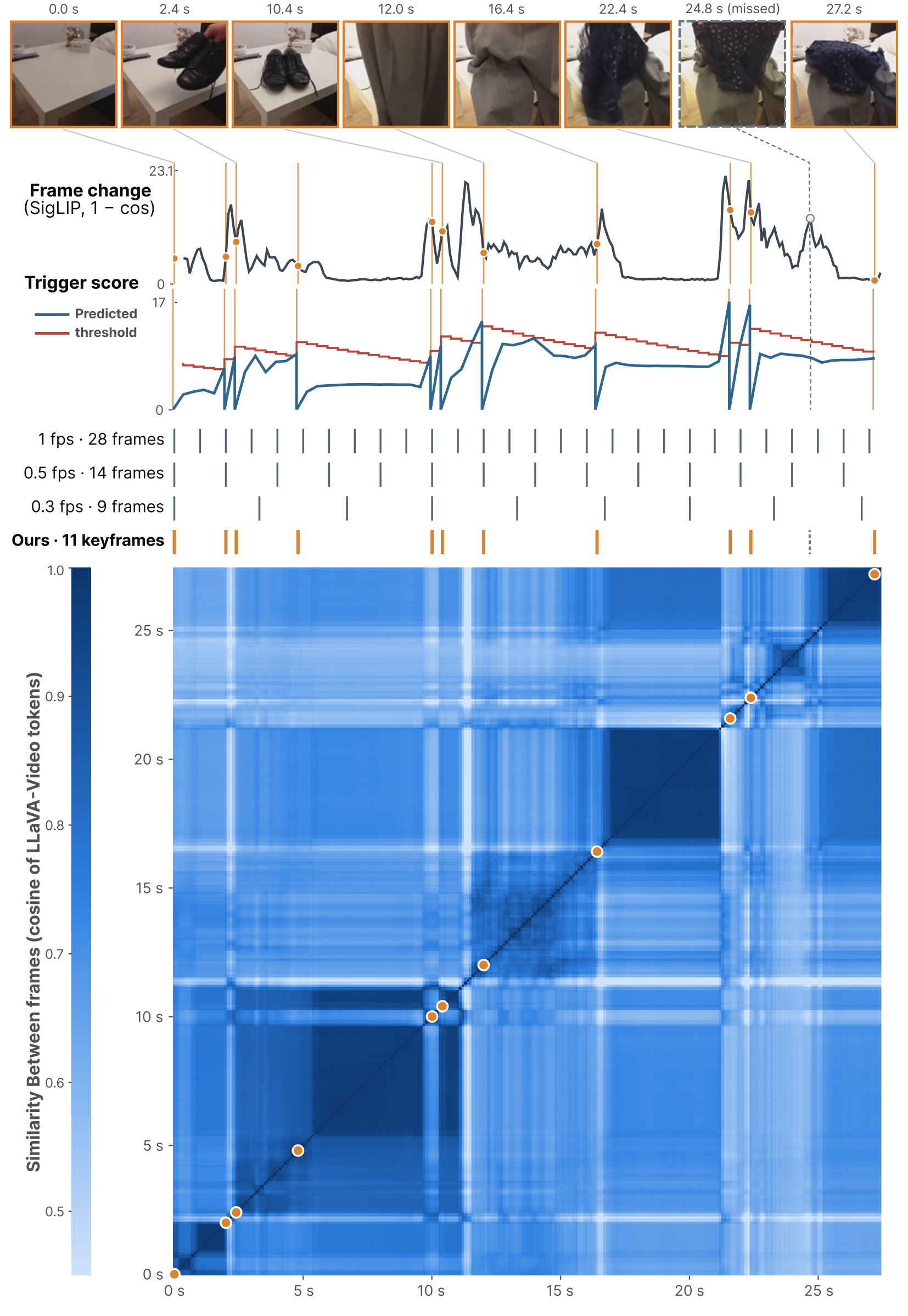}
    \vspace{-8mm}
    \caption{\textbf{Event-triggered RGB acquisition prioritizes informative visual changes.}
    Our event-based trigger (blue) adaptively selects RGB keyframes (orange) based on predicted semantic changes and a dynamic threshold (red).
    In the frame-similarity matrix (bottom), lighter regions indicate lower similarity, revealing that triggered keyframes align with transitions between visually consistent segments.
    By focusing on meaningful changes rather than uniform sampling, \model covers the video with only 11 keyframes, compared to 28 frames at 1 fps.}
    \label{fig:Trigger_sim}
\end{figure}

In Table~\ref{tab:main_experiment} (Part~II), we first compare the RGB-Tuned Control under $2$\,fps, $1$\,fps and $0.3$\,fps sampling. Reducing RGB sampling to $0.3$\,fps substantially degrades temporal reasoning (by 4.1--9.5\%), while NExT-QA drops by only 1.5\%. We then compare Interval ($0.3$\,fpsfps) with Ours (Triggered RGB) at the same average sampling rate, isolating the effect of event-triggered keyframe selection. Triggering improves TempCompass (+2.5\%) and TimeBlind (+5.7\%), but slightly reduces TOMATO (-0.5\%). 
As the qualitative visualization in Fig.~\ref{fig:Trigger_sim}, our event-predicted trigger score reasonably tracks visual feature changes (SigLIP distance) and adaptively triggers keyframes at the boundaries of visually similar frame blocks. Although this avoids redundant sampling within static intervals (11 vs.\ 28 frames at 1 fps), capturing only boundary frames still discards fine-grained dynamics during ongoing motion. 
Together, these results suggest that better keyframe selection alone cannot fully recover continuous motion information under sparse RGB sampling.

\vspace{-4mm}
\paragraph{Event-RGB Multimodal Fusion.}
As shown in Table~\ref{tab:main_experiment} (Part~II), our full model (Ours (Event + RGB)) improves average accuracy from 49.3\% to 53.7\% over the RGB-Tuned Control with Interval (0.3 fps), approaching the 2 fps reference (54.2\%) within just 0.5\% while reducing visual tokens by 76\% (105 vs. 432 Tokens/sec). Compared with Ours (Triggered RGB) at the same 0.3 fps rate, adding event tokens improves all four temporal benchmarks by 1.9--5.7\%, demonstrating the value of inter-frame motion cues. Moreover, our model recovers 63\% of the accuracy drop on MotionBench and even surpasses the 2 fps baseline on the other three temporal benchmarks, while outperforming the Interval (1 fps) RGB-only baseline across all temporal benchmarks using less than half the tokens (105 vs.\ 222 Tokens/sec). Gains on appearance-oriented benchmarks are smaller (+2.2\% on PerceptionTest and +0.4\% on NExT-QA), highlighting the complementary roles of events for temporal dynamics and RGB for static semantics.

\providecommand{\plusevt}{\hspace{1em}+\,\textbf{Event}}
\begin{table}[t]
\centering
\small
\setlength{\tabcolsep}{1.1pt}
\setlength{\fboxsep}{1.0pt}
\renewcommand{\arraystretch}{1}
\vspace{-2mm}
\caption{\textbf{RGB sampling rate and token efficiency.} Effect of adding event tokens across different event-triggered RGB sampling rates. Gray multipliers indicate token usage relative to the 0.3\,fps RGB-only baseline.}
\vspace{-2mm}
\label{tab:abl_token_eff}
\begin{adjustbox}{max width=\columnwidth}
\begin{tabular}{@{}l ccc ccc@{}}
\toprule
 \multirow{2}{*}{\textbf{\hstack{RGB \\ Sampling}}}   & \multicolumn{3}{c}{\textbf{TempCompass~\cite{liu2024tempcompass}}} & \multicolumn{3}{c}{\textbf{PerceptionTest~\cite{patraucean2023perception}}} \\
\cmidrule(lr){2-4} \cmidrule(l){5-7}
 & \textbf{Frames} & \textbf{Tokens/sec} & \textbf{Acc.} & \textbf{Frames} & \textbf{Tokens/sec} & \textbf{Acc.} \\
\midrule

Trigger (0.3 fps)     & 4.6  & 82\tx{1.0}  & 65.5\dlt{$\pm$0.0} & 8.0  & 72\tx{1.0}  & 64.2\dlt{$\pm$0.0} \\
\plusevt              & 4.6  & 108\tx{1.3} & \csecond{68.9}\dlt{$+$3.4} & 8.0 & 98\tx{1.4} & \csecond{66.2}\dlt{$+$2.0} \\
\addlinespace[3pt]
Trigger (0.5 fps)     & 7.0  & 126\tx{1.5} & 67.0\dlt{$+$1.5} & 12.8 & 114\tx{1.6} & 65.3\dlt{$+$1.1} \\
\plusevt              & 7.0  & 153\tx{1.9} & \cthird{68.3}\dlt{$+$2.8} & 12.8 & 141\tx{2.0} & \cfirst{67.0}\dlt{$+$2.8} \\
\addlinespace[3pt]
Trigger (1 fps)       & 13.0 & 232\tx{2.8} & 67.7\dlt{$+$2.2} & 24.5 & 219\tx{3.0} & \cthird{65.6}\dlt{$+$1.4} \\
\plusevt              & 13.0 & 261\tx{3.2} & \cfirst{69.2}\dlt{$+$3.7} & 24.5 & 248\tx{3.4} & \cfirst{67.0}\dlt{$+$2.8} \\
\bottomrule
\end{tabular}
\end{adjustbox}
\end{table}
\vspace{-2mm}
\begin{table}[t]
\centering
\small
\setlength{\tabcolsep}{4pt}
\setlength{\fboxsep}{1.0pt}
\renewcommand{\arraystretch}{1.0}

\caption{\textbf{Event representation ablation.} Removing, zeroing, or swapping event tokens degrades accuracy, confirming their information contribution. RGB keyframes and model weights remain fixed. Gray values indicate differences from intact tokens.}
\label{tab:abl_event_repr}
\vspace{-2mm}
\resizebox{\columnwidth}{!}{%
\begin{tabular}{l l cc}
\toprule
\textbf{Type} & \textbf{Event Token Modification} & \textbf{\hstack{Temp\\Compass~\cite{liu2024tempcompass}}} & \textbf{\hstack{Perception\\Test~\cite{patraucean2023perception}}} \\
\midrule
Intact   & Original event tokens               & 68.9\dltbox      & 66.2\dltbox \\
Removed  & Event tokens removed   & 65.5\dlt{$-$3.4} & 64.2\dlt{$-$2.0} \\
Zeroed   & Features set to zero    & 66.5\dlt{$-$2.4} & 64.5\dlt{$-$1.7} \\
Swapped  & Tokens from unrelated videos     & 65.8\dlt{$-$3.1} & 64.4\dlt{$-$1.8} \\
\bottomrule
\end{tabular}%
}
\end{table}

\vspace{+2mm}
\subsection{Ablation Study}
\label{sec:ablation}

\noindent\textbf{RGB Sampling and Token Efficiency.}
Table~\ref{tab:abl_token_eff} evaluates event-triggered RGB sampling across different rates with and without event tokens. At 0.3 fps, adding event tokens costs only 26 additional Tokens/sec ($1.3\times$--$1.4\times$ the baseline) yet yields larger gains than increasing RGB triggering to 1 fps (+3.4\% vs.\ +2.2\% on TempCompass; +2.0\% vs.\ +1.4\% on PerceptionTest), outperforming 1 fps triggered RGB alone at less than half the token budget ($1.3\times$ vs.\ $2.8\times$ and $1.4\times$ vs.\ $3.0\times$). Notably, this advantage is more pronounced on motion-centric TempCompass (+1.2\% over 1 fps triggered RGB) than on PerceptionTest (+0.6\%), which involves more general semantic reasoning. As illustrated in Fig.~\ref{fig:radar}, event-driven gains concentrate on motion-intensive categories (e.g., direction, speed, camera motion, and repetition), whereas improvements on semantic categories are smaller. Across the sampling rates in Table~\ref{tab:abl_token_eff}, event-token gains peak at 0.3 fps and generally diminish as denser RGB frames partially recover inter-frame motion changes on their own (+3.4\%, +1.3\%, and +1.5\% on TempCompass; +2.0\%, +1.7\%, and +1.4\% on PerceptionTest), highlighting their value for low-rate video understanding. 

\vspace{-4mm}
\paragraph{Event Representation.}

To verify that the gains from event tokens arise from meaningful temporal information rather than additional token slots acting as registers or attention sinks~\cite{darcet2024vision,xiao2024efficient}, we conduct three inference-time ablations while keeping RGB keyframes and model weights fixed (Table~\ref{tab:abl_event_repr}): removing event tokens (\emph{Removed}), zeroing their features while preserving token slots (\emph{Zeroed}), and replacing them with tokens from unrelated videos (\emph{Swapped}). Compared with intact event tokens, \emph{Removed} reduces accuracy by 3.4\% on TempCompass and 2.0\% on PerceptionTest, while \emph{Zeroed} and \emph{Swapped} similarly degrade accuracy by 1.7--3.1\%. These consistent drops demonstrate that the improvements stem from meaningful inter-frame event information rather than structural token artifacts.

\vspace{-4mm}
\paragraph{On-Device Deployment Analysis.}
\label{sec:system_power}
To assess the feasibility of always-on operation on battery-powered edge devices where VLM inference is offloaded to the cloud, we profile our inference-time pipeline across power, compute, and transmission (Table~\ref{tab:system_power}):
\textbf{(1)~Power:} Adaptive gating substantially reduces sensing power, cutting RGB wake-ups by $3.3\times$ vs.\ $1\,\text{fps}$ ($100\times$ vs.\ $30\,\text{fps}$). Pairing always-on event sensing ($3\,\text{mW}$, GenX320~\cite{prophesee_genx320}) with ${\sim}0.3\,\text{fps}$ RGB capture ($140\,\text{mW}$ active, OV5647~\cite{ov5647_datasheet}) lowers average sensor power largely, keeping the RGB pipeline mostly in standby.
\textbf{(2)~Compute:} Continuous event encoding incurs only a small computational overhead. Our event branch requires just $4.44\,\text{M}$ parameters and $8.95\,\text{GFLOP/s}$ at $2.5\,\text{Hz}$ with constant memory; even with $0.3\,\text{fps}$ keyframe encoding ($22.0\,\text{GFLOP/s}$ total), on-device compute remains ${\sim}2\times$ below $1\,\text{fps}$ algorithmic H.264 encoding~\cite{huang20051} and $30\times$--$60\times$ below $30\,\text{fps}$ encoding or cloud-side SigLIP. 
\textbf{(3)~Transmission:} Offloading compact tokens with gated keyframes substantially reduces communication cost. Streaming FP16 event tokens takes only $92\,\text{kbit/s}$ (${\sim}180\times$ below raw event voxels), and adding ${\sim}0.3\,\text{fps}$ JPEG keyframes brings total uplink to ${\sim}140\,\text{kbit/s}$, avoiding megabit-level video streams while reducing cloud RGB encoding.

\begin{table}[t]
\centering
\small
\setlength{\tabcolsep}{6pt}
\vspace{-4mm}
\caption{\textbf{On-device parameters and compute.} Analytical profile of the always-on inference-time event branch ($0.4\,\text{s}$ voxel, $2.5\,\text{Hz}$) compared with the LLaVA-Video RGB encoder (SigLIP-SO400M~\cite{siglip}, $384^{2}$ at $1\,\text{fps}$) and an algorithmic 720p30 H.264 encoder reference~\cite{huang20051}.}
\label{tab:system_power}
\begin{adjustbox}{max width=\columnwidth}
\begin{tabular}{@{}lrr@{}}
\toprule
Module / Baseline                      & Params          & GFLOP/s \\
\midrule
Event Voxel Backbone                   & $3.47\,\text{M}$ & $8.66$ \\
Event Tokenization Head                             & $0.90\,\text{M}$ & $0.29$ \\
Event-Trigger-RGB Head                           & $0.07\,\text{M}$ & $<0.001$ \\
\textbf{Event Branch (ours, 2.5\,Hz)} & $\mathbf{4.44\,\text{M}}$ & $\mathbf{8.95}$ \\
\midrule
RGB Encoder (SigLIP-SO400M, 1\,fps)    & ${\sim}400\,\text{M}$ & $1.2\times10^{3}$ \\
H.264 Encoder (720p30, ref.)           & ---              & $1.3\times10^{3}$ \\
\bottomrule
\end{tabular}
\end{adjustbox}
\end{table}

\begin{figure}[t]
\centering
\includegraphics[width=\columnwidth]{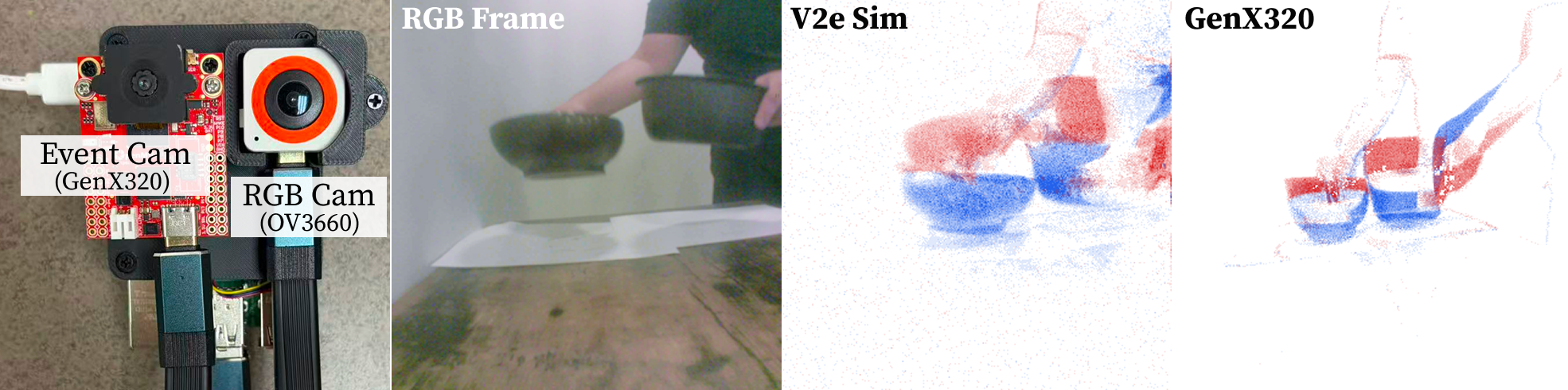}

\vspace{2mm}
\footnotesize
\renewcommand{\arraystretch}{1.0}
\begin{tabular*}{\columnwidth}
{@{\extracolsep{\fill}}lccc@{}}
\toprule
\textbf{Input Setting} &
\textbf{Event Source} &
\textbf{Acc. (\%)} &
\textbf{$\Delta$ Trigger} \\
\midrule

RGB Interval (0.3 fps) & -- & 57.0 & $-0.3$ \\
RGB Interval (1 fps)   & -- & 63.7 & $+6.4$ \\
RGB Interval (2 fps)   & -- & 64.0 & $+6.7$ \\
RGB Trigger (0.3 fps)  & -- & 57.3 & -- \\
\textbf{\qquad + Event} & Simulated (V2e) & \textbf{62.7} & \textbf{+5.4} \\
\textbf{\qquad + Event} & Real (GenX320)  & \underline{\textbf{62.0}} & \textbf{+4.7} \\

\bottomrule
\end{tabular*}

\vspace{-1mm}
\caption{\textbf{Sim-to-real setup and evaluation.} \textbf{Top:} Our data collection setup, RGB frame, simulated events (v2e), and real events (GenX320).
\textbf{Bottom:} Accuracy on 300 questions from 120 our own-collected real-world clips. Real events improve over triggered RGB by 4.7\%, with only a 0.7\% gap to simulated events.}
\label{fig:sim2real}
\end{figure}

\vspace{-4mm}
\paragraph{Sim-to-real Evaluation.}

To evaluate sim-to-real transfer, we collect 120 real-world clips (300 questions) using synchronized RGB and GenX320 event cameras (top row in Fig.~\ref{fig:sim2real}). Using identical RGB keyframes and model weights, we compare simulated (V2e) and real (GenX320) events. As shown in Fig.~\ref{fig:sim2real}, real events improve accuracy from 57.3\% (RGB Trigger) to 62.0\% (+4.7\%), retaining 87\% of the gain achieved by simulated events (+5.4\%). With only a 0.7\% sim-to-real gap, demonstrating effective transfer to real-world event sensing without additional fine-tuning.

\label{sim-2-real}
\section{Conclusion \& Discussion}
\label{sec:conclusion}

We present \model, an event-RGB VLM that enables efficient, always-on visual perception through continuous event sensing and on-demand RGB acquisition. A lightweight event encoder jointly controls RGB acquisition and preserves inter-frame dynamics as compact event tokens, reducing sensing, computation, and transmission costs. Across six video QA benchmarks, \model\ achieves accuracy comparable to a 2 fps RGB baseline with only one-fourth of its visual tokens. Beyond improving VLM inference efficiency, our work shifts optimization upstream to the sensing stage, establishing a sensor--model co-design paradigm for resource-constrained visual intelligence. We envision this approach enabling a new generation of always-on VLMs for mobile devices, wearable assistants, and embodied AI systems.

\noindent \textbf{Limitations and Future Work.} While our results demonstrate promising feasibility, real-world edge deployment still faces system bottlenecks like RGB wake-up latency and continuous NPU power overhead. Furthermore, our framework currently builds upon a non-streaming VLM backbone where visual tokens accumulate linearly over time; extending it to a true streaming architecture with scaled-up training data remains a key future direction. Finally, while our trigger dynamically adapts to scene changes, its heuristic rate control and coarse spatial pooling remain suboptimal, motivating learnable and more generalizable policies.

\label{headings}

{
    \small
    \bibliographystyle{ieeenat_fullname}
    \bibliography{citations,event_vlm_additional_refs}
}

\clearpage
\setcounter{page}{1}
\setcounter{section}{0}
\addcontentsline{toc}{section}{Appendices}
\renewcommand{\thesection}{\Alph{section}}

\maketitlesupplementary

\begin{figure*}[t]
    \centering
    \includegraphics[width=0.9\linewidth]{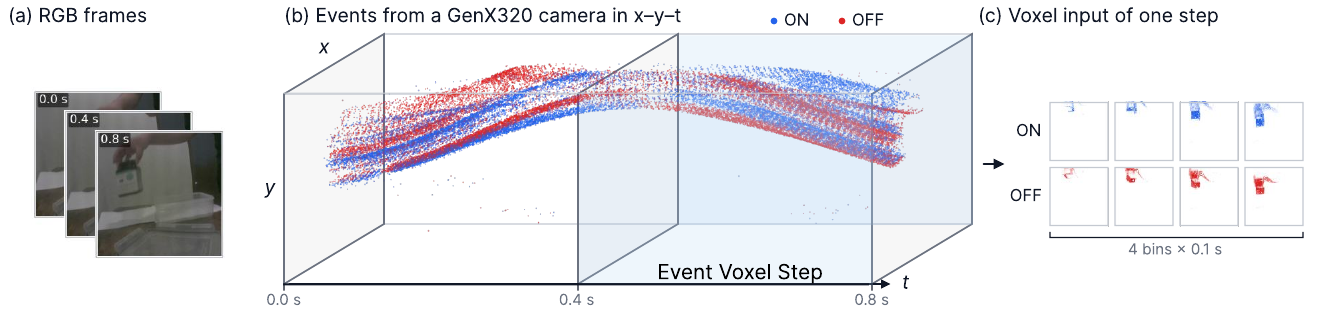}
    \caption{\textbf{From RGB frames to event voxels.}
    (a) RGB frames of a real clip. (b) Events from a synchronized GenX320
    camera in $x$-$y$-$t$ space (blue: ON, red: OFF); events appear only
    where the scene changes, and fill the time between frames. (c) The
    shaded 0.4\,s step as our voxel input
    (Sec.~\ref{sec:event_encoder}): per-polarity histograms of its four
    0.1\,s bins.}
    \label{fig:sm-event-primer}
    \vspace{-2mm}
\end{figure*}

\noindent This supplementary material is organized as follows:
\begin{itemize}[leftmargin=*,itemsep=0pt,topsep=2pt]
    \item Sec.~\ref{sec:supp_event_primer} introduces the background of event cameras and how they differ from RGB cameras.
    \item Sec.~\ref{sec:supp_impl} gives implementation details omitted from the main paper including event simulation, training, and triggered RGB acquisition. It expands the model and training descriptions in Secs.~\ref{sec:event_encoder}--\ref{sec:training_objectives} and the experimental setup in Sec.~\ref{sec:exp_setup}.
    \item Sec.~\ref{sec:supp_qual} shows more qualitative results that demos two complementary roles of our framework: triggering on real events and question-answering examples. These examples complement
the main results and ablation analysis in
Secs.~\ref{sec:main_results} and~\ref{sec:ablation}.
    \item Sec.~\ref{sec:supp_quant} breaks down the main results (Table~\ref{tab:main_experiment}, Sec.~\ref{sec:main_results}) by the question categories of each benchmark.  This section further analyzes the benchmark results.
    \item Sec.~\ref{sec:supp_limit} discusses representative failure cases and limitations, including fine-grained motion ambiguity, missed RGB triggers, and the simulation-to-real gap. It expands the limitations discussed in Sec.~\ref{sec:conclusion}.
\end{itemize}

\section{Event Camera Primer}
\label{sec:supp_event_primer}

For readers less familiar with event cameras, we summarize their sensing
principle and the properties that motivate our design;
see~\cite{gallego2022event} for a comprehensive survey.
Fig.~\ref{fig:sm-event-primer} walks through a real clip: (a) RGB frames,
(b) the events a synchronized GenX320 camera records between them, and
(c) how a 0.4\,s slice of these events becomes our encoder's input.
The paragraphs below follow this order.

\paragraph{Sensing principle.}
An RGB camera integrates light over a fixed exposure and outputs full frames
at a fixed rate. An event camera instead has independent pixels, each
tracking its log intensity $\log I(x,y,t)$ and emitting an event whenever the
change since its last event reaches a contrast threshold $C$:
\begin{equation}
\begin{aligned}
&\left|\log I(x,y,t)-\log I(x,y,t_{\mathrm{last}})\right|\geq C \\
&\qquad\Rightarrow\; e=(x,y,t,p),
\end{aligned}
\label{eq:supp_event_generation}
\end{equation}
where the polarity $p=+1$ (ON) marks a brightness increase and $p=-1$ (OFF) a decrease; this is the
event tuple of Sec.~\ref{sec:overall_framework}. The output thus records
\emph{where and when} brightness changes: a static scene seen by a static
camera yields few events beyond sensor noise, while a moving edge leaves a
dense, finely timed trail (Fig.~\ref{fig:sm-event-primer}b). When the camera
itself moves, as on a head-worn device, edges across the whole view fire.

\paragraph{Comparison with RGB cameras.}
Table~\ref{tab:sm-rgb-vs-event} compares the two sensors. Event cameras offer
microsecond-level temporal resolution, high dynamic range, and milliwatt-level
sensor power, with data rates that scale with scene activity. Because they
measure \emph{changes}, they carry no color or absolute intensity and nothing
that is static relative to the sensor. Appearance is hard to recover from
events, and the VLM was pretrained on RGB, so we keep RGB frames as appearance
anchors and use events for what happens between them.

\begin{table}[b]
\centering
\small
\setlength{\tabcolsep}{3pt}
\caption{\textbf{RGB vs.\ event cameras.} Event cameras trade
appearance for change-driven, high-rate, low-power sensing. General
properties follow~\cite{gallego2022event}; power refers to the sensors
used in this work (OV5647 RGB, GenX320 event).}
\label{tab:sm-rgb-vs-event}
\begin{tabularx}{\linewidth}{@{}l >{\raggedright\arraybackslash}X >{\raggedright\arraybackslash}X@{}}
\toprule
 & \textbf{RGB camera} & \textbf{Event camera} \\
\midrule
Output          & Frames at fixed rate          & Asynchronous events \\
Measures        & Intensity \& color            & Log-intensity change \\
Temporal res.   & 33\,ms (30\,fps)              & \textbf{$\mu$s-level} \\
Dynamic range   & ${\sim}60$\,dB                & \textbf{$>$120\,dB} \\
Static scene    & Redundant frames              & \textbf{Almost no output} \\
Color \& texture & \textbf{\cmark}              & \xmark \\
Sensor power    & 140\,mW~\cite{ov5647_datasheet} & \textbf{3\,mW}~\cite{prophesee_genx320} \\
\bottomrule
\end{tabularx}
\end{table}

\paragraph{Relevance to our design.}
Within each $100\,\mathrm{ms}$ bin we count positive and negative events per
pixel, giving a two-channel histogram (Fig.~\ref{fig:sm-event-primer}c); four
consecutive bins form one $0.4\,\mathrm{s}$ step, the input unit of the event
encoder (Sec.~\ref{sec:event_encoder}). The bin width is our choice, not a
sensor limit. Three properties connect to our framework:
(i)~events arrive continuously and causally, so a lightweight recurrent
trigger head can read the event encoder's features, predict how much the RGB
appearance has changed since the last keyframe, and request a new frame when
this exceeds an adaptive threshold;
(ii)~their low sensing power would allow the event camera to stay on while
the RGB pipeline is kept mostly idle;
(iii)~their fine temporal resolution covers the intervals between sparse
keyframes, and the event tokens carry this motion to the VLM.

\paragraph{Event data in this work.}
Existing video QA benchmarks provide RGB videos only. We therefore
synthesize events with v2e~\cite{hu-v2e-2021}, which temporally upsamples
the input frames and applies the pixel model of
Eq.~\ref{eq:supp_event_generation} together with realistic sensor noise.
Its parameters are calibrated to the GenX320
camera~\cite{prophesee_genx320} (details in Sec.~\ref{sec:supp_event_sim}).
To verify that the conclusions transfer to real sensors, we further
collect clips with a GenX320 synchronized with an RGB camera
(Sec.~\ref{sim-2-real}).

\section{Implementation Details}
\label{sec:supp_impl}

This section details three components of the main paper:
event data simulation (Sec.~\ref{sec:exp_setup}),
model training (Sec.~\ref{sec:training_objectives}),
and event-triggered RGB acquisition (Sec.~\ref{sec:event_encoder}),
in Secs.~\ref{sec:supp_event_sim}--\ref{sec:supp_trigger}.

\subsection{Event Data Simulation}
\label{sec:supp_event_sim}

\begin{table}[t]
\centering
\small
\setlength{\tabcolsep}{4pt}
\caption{\textbf{v2e simulation parameters}, configured to match the
default biases of the GenX320 camera. The same parameters were used for all simulated event data and for the
simulated side of the real-capture study.}
\label{tab:sm-v2e-params}
\begin{tabular}{l c}
\toprule
\textbf{Parameter} & \textbf{Value} \\
\midrule
Output resolution            & $320\times320$ (stretched, no crop) \\
Temporal resolution          &  $10\,\mathrm{ms}$ \\
Contrast threshold $C_{+}$ / $C_{-}$ & $0.22$ / $0.25$ \\
Threshold variation $\sigma_C$ & $0.03$ \\
Photoreceptor cutoff         & $1000$\,Hz \\
Shot noise rate              & $0.5$\,Hz/pixel \\
Leak event rate              & $0.1$\,Hz/pixel \\
Refractory period            & $0.2$\,ms \\
\bottomrule
\end{tabular}
\end{table}

v2e~\cite{hu-v2e-2021} simulates an event camera from ordinary video: it interpolates intermediate frames with Super SloMo~\cite{jiang2018super} to recover fine temporal detail, then lets each pixel emit an ON or OFF event whenever its log intensity changes by more than a contrast threshold, with modelled threshold mismatch, photoreceptor bandwidth, noise and refractory period. We use v2e to convert all training videos and evaluation benchmarks into event streams at the $320\times320$ resolution of the GenX320, with parameters set to follow the camera's default biases (Table~\ref{tab:sm-v2e-params}).

\subsection{Training Details}
\label{sec:supp_training}

\paragraph{Training data composition}
The event encoder is pre-trained on 32.5K clips: 20K from Something-Something~v2 (SSv2), plus 12.5k clips from  LLaVA-Video-178K.
The trigger head is trained on 4.5K videos drawn equally from SSv2 and llava-video-178k.
The VLM is trained in two stages.
Stage~1 aligns the event projector using 14K caption rows from MotionBench caption-train and temporally ordered CLEVRER event descriptions, only official training splits are used.
Stage~2 trains on captioning and then on question answering.
The captioning phase (75K rows) uses SSv2 action captions together with the stage-1 captions.
The QA phase (38K rows) uses 20K QA pairs from LLaVA-Video-178K, 13.7K CLEVRER questions on event recognition and temporal order, and 4K caption rows replayed from the captioning phase.

\paragraph{Training parameters}
The event encoder is trained for 30K steps on 4 GPUs with AdamW (learning rate $2\times10^{-4}$, weight decay 0.05, cosine decay) and length-bucketed batches of about 480 voxels per GPU. Each training sample pairs a start frame with a frame sequence of $K\in\{1,\dots,25\}$ steps of 0.4\,s (0.4--10\,s, drawn uniformly). The encoder reads the events after the start frame step by step and is supervised at every step against the frozen LLaVA-Video SigLIP features (penultimate layer) of the frame at that step's end.
The trigger head is a single-layer GRU with hidden size 64, followed by a linear layer that outputs $\widehat{d}_\ell$.
The trigger head is trained on frozen encoder features with AdamW (learning rate $10^{-3}$), batch size 64, for 12 epochs.
 The VLM starts from LLaVA-Video-7B-Qwen2; the SigLIP tower, the RGB projector and the event backbone stay frozen throughout. Training has two stages on 4$\times$A100 GPUs with a maximum sequence length of 32K, cosine decay and 3\% warm-up.
Stage 1 (projector warm-up) trains only the event projector and the modality markers on caption data, for 8K steps at learning rate $10^{-5}$ with a global batch size of 8.
Stage 2 (instruction tuning) fine-tunes the language model with LoRA (rank 128, $\alpha=256$), together with the event projector, the markers, the encoder adapter and the tokenization head, with a global batch size of 4. It runs in two steps of one epoch each. The caption step trains on captions with event intervals of a fixed 6\,s, at learning rates of $5\times10^{-5}$ (LoRA), $3\times10^{-5}$ (projector and markers) and $1\times10^{-5}$ (encoder adapter and tokenization head). Its LoRA is then merged into the model, and the question-answering step trains on multiple-choice and open-ended questions with a replay of captions, with intervals drawn from 2--10\,s and all learning rates halved.

\begin{figure*}[t]
    \centering
    \includegraphics[width=0.98\linewidth]{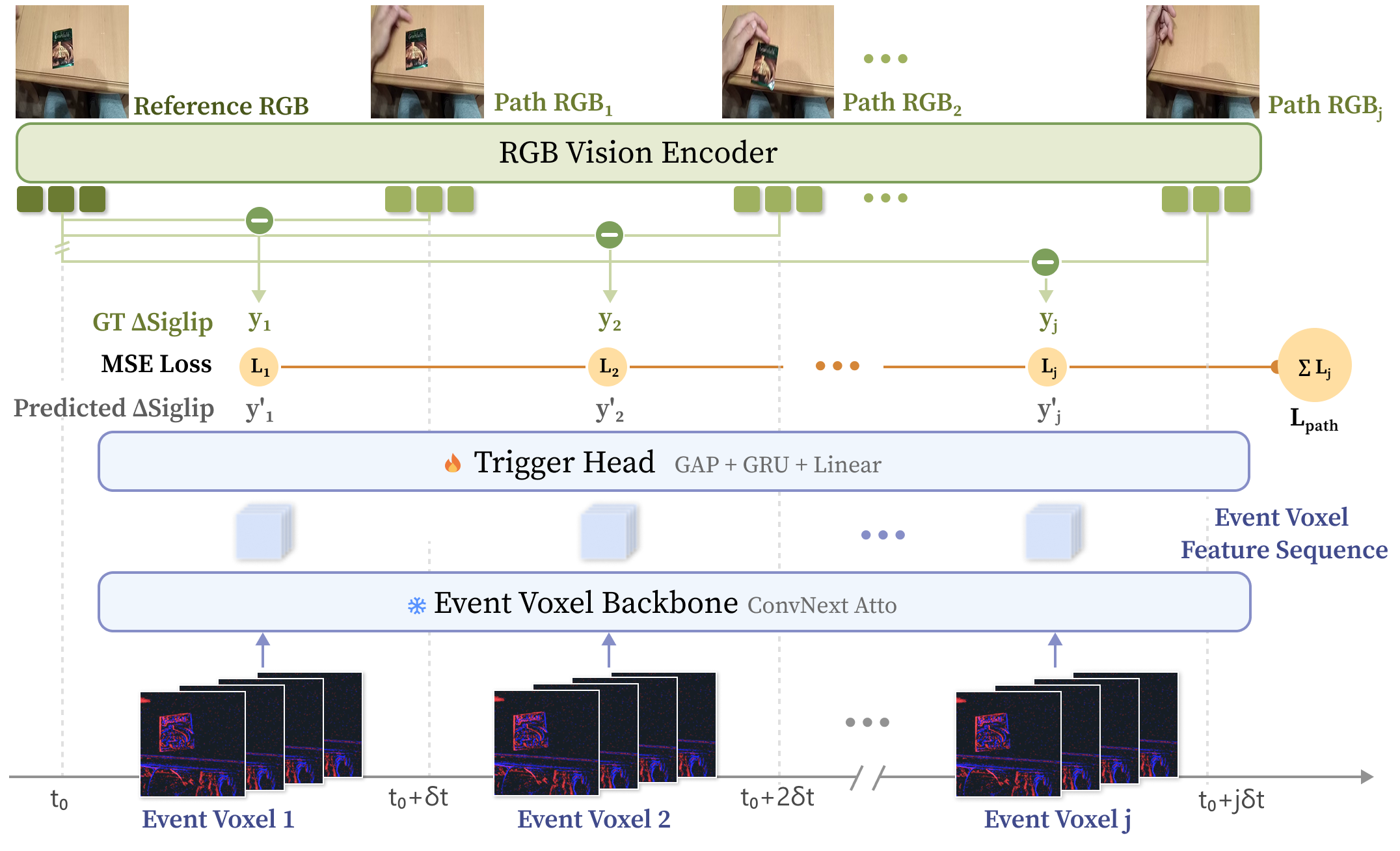}
    \caption{\textbf{Event-Trigger-RGB prediction loss.}
    At each voxel endpoint, the trigger head predicts the semantic
    change $\widehat{d}_\ell$ ($y'_\ell$) from events. Its target $d_\ell$
    ($y_\ell$) is the RGB-encoder feature difference between the
    intermediate frame and the reference frame. Intermediate frames are
    used only in training.}
    \label{fig:sm-trigger-loss}
    \vspace{-2mm}
\end{figure*}

\paragraph{Event-Trigger-RGB Prediction Loss.}

Fig.~\ref{fig:sm-trigger-loss} illustrates the trigger supervision
in Eq.~\ref{eq:trigger_supervision}.
Within an RGB interval starting at $\mI_{r_j}$, the frozen voxel
backbone encodes each event voxel into $\mV_\ell$, and the trigger head
predicts a change score $\widehat{d}_\ell$ at every voxel endpoint
$t_\ell$ (Eq.~\ref{eq:trigger_prediction}).
During training, we additionally sample the RGB frame $\mI_{t_\ell}$
at each endpoint and use its feature difference from $\mI_{r_j}$
under the frozen RGB encoder as the target $d_\ell$.
Since all targets share the same reference frame, $d_\ell$ measures the
\textbf{cumulative semantic change since the last acquisition}, which is
exactly the quantity thresholded at inference.
Defining the target in the feature space of the VLM's own encoder makes
the trigger respond to semantic changes rather than low-level appearance
variations, and dense supervision at every voxel step allows a trigger
at any point within the interval.
The intermediate frames $\mI_{t_\ell}$ are used only for training; at
inference, $\widehat{d}_\ell$ is predicted \textbf{from events alone}.

\subsection{
Event-Triggered RGB Acquisition
}
\label{sec:supp_trigger}

\paragraph{Inference-Time RGB Triggering and Budget Control.}

To keep the average RGB rate at a target of $\rho$ fps, we adopt a
token bucket similar to~\cite{cai2026color}. Its level
$\beta_\ell\in[0,B]$ gains $\rho$ tokens per second up to capacity $B$
and loses one token per acquisition. The bucket level modulates the
trigger threshold:
\begin{equation}
\gamma_\ell =
c\cdot\exp\left(
\kappa\left(\frac{1}{2}-\frac{\beta_\ell}{B}\right)
\right),
\label{eq:supp_trigger_threshold}
\end{equation}
where $c$ is the threshold at a half-full bucket and $\kappa$ controls
its sensitivity to the bucket level ($\kappa=0$ gives a constant
threshold). A nearly empty bucket raises the threshold and suppresses
acquisition, whereas a full bucket lowers it and encourages acquisition.

At each voxel step $\ell$, an RGB frame is acquired if
$\widehat{d}_\ell\geq\gamma_\ell$ and $\beta_\ell\geq1$; the bucket
then consumes one token and the recurrent state is reset to
$\vh_\ell=\mathbf{0}$.
Two details complete the policy.
(i)~\textbf{Forced trigger:} if no trigger fires within
$10\,\mathrm{s}$ ($L=25$ voxels, the maximum interval used in
training), an RGB frame is acquired regardless of $\widehat{d}_\ell$.
(ii)~\textbf{Calibration:} the base threshold $c$ is calibrated on
480 training videos so that the average acquisition rate matches
$\rho$; we use $\rho=0.3$ fps unless otherwise stated. For the main results we use a bucket of capacity $B=5$ that starts half full ($\beta_0=2.5$) with $\kappa=8$, for which the calibrated base threshold is $c=13.62$ at $\rho=0.3$ fps.

\section{More Qualitative Results}
\label{sec:supp_qual}

\paragraph{Trigger sim-to-real}
\begin{figure*}
    \label{fig:trigger_sim&real}
    \centering
    \begin{subfigure}[t]{0.5\linewidth}
        \centering
        \includegraphics[width=0.95\linewidth]{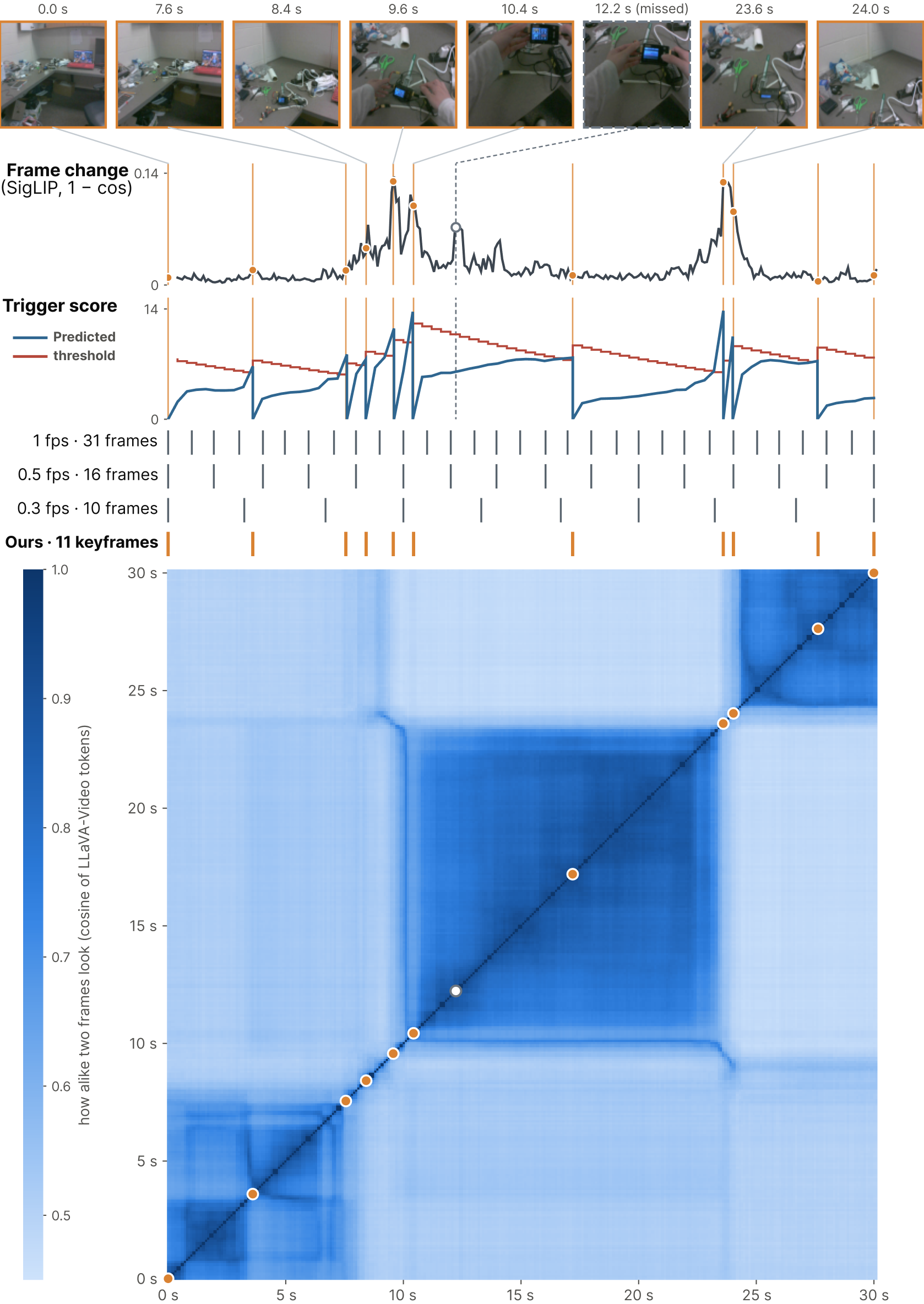}
        \caption{Simulated event trigger RGB acquisition (v2e)}
        \label{fig:trigger_sim}
    \end{subfigure}
    \hfill
    \begin{subfigure}[t]{0.48\linewidth}
        \centering
        \includegraphics[width=\linewidth]{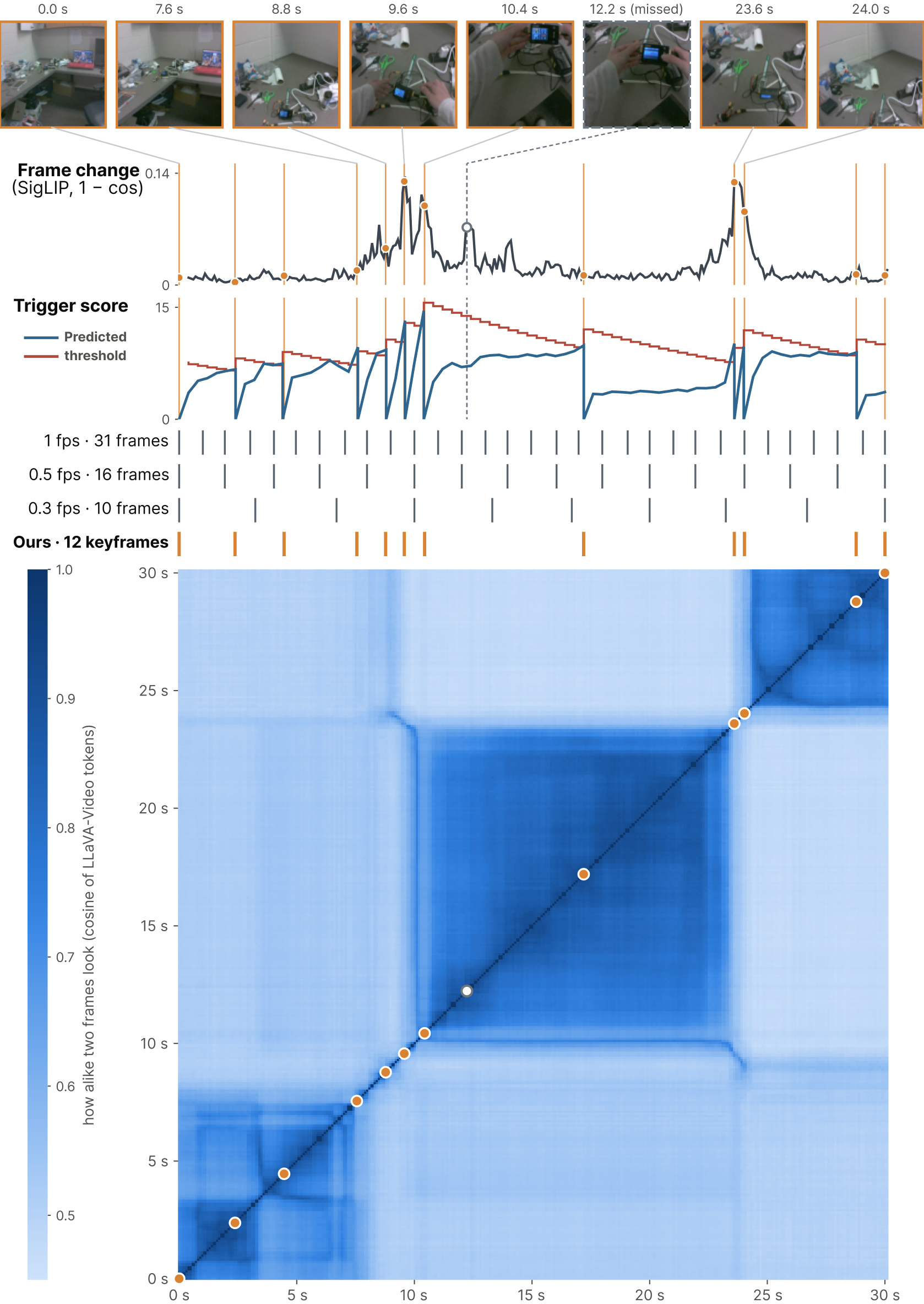}
        \caption{Real event trigger RGB acquisition (genx320)}
        \label{fig:trigger_real}
    \end{subfigure}
    \vspace{-2mm}
    \caption{\textbf{Triggering on simulated vs.\ real events.}The same trigger head selects RGB keyframes from v2e events simulated from the RGB (\subref{fig:trigger_sim}) and from real GenX320 events recorded alongside it (\subref{fig:trigger_real}). The two event sources give nearly the same keyframes:
    8 of the 11 simulated triggers coincide with real ones, and both concentrate 4--5 keyframes on the two scene transitions (7.5--10.5\,s and 23.6--24\,s), the
    block boundaries in the frame-similarity matrix, where 0.3\,fps sampling places one. The real events add one trigger in the near-static opening; both miss the brief
    hand motion at 12.2\,s (gray).}
\end{figure*}
Fig.~\ref{fig:trigger_sim} visualizes the trigger on a
30s our collected video using simulated v2e data and real GenX320 sensor data as input. For both sources, the change predicted from events closely \textbf{tracks the true SigLIP feature change} of the RGB stream, and the resulting triggers concentrate around the \textbf{boundaries of the annotated actions}, while long static segments receive few or no keyframes. However, the real events add one trigger in the near-static opening and both miss the brief hand motion at 12.2 s (gray), showing the gap between simulation and real sensor, as well as the potential of better trigger policies.

\paragraph{Question answering examples.}

\begin{figure*}[t]
    \centering
    \includegraphics[width=\linewidth]{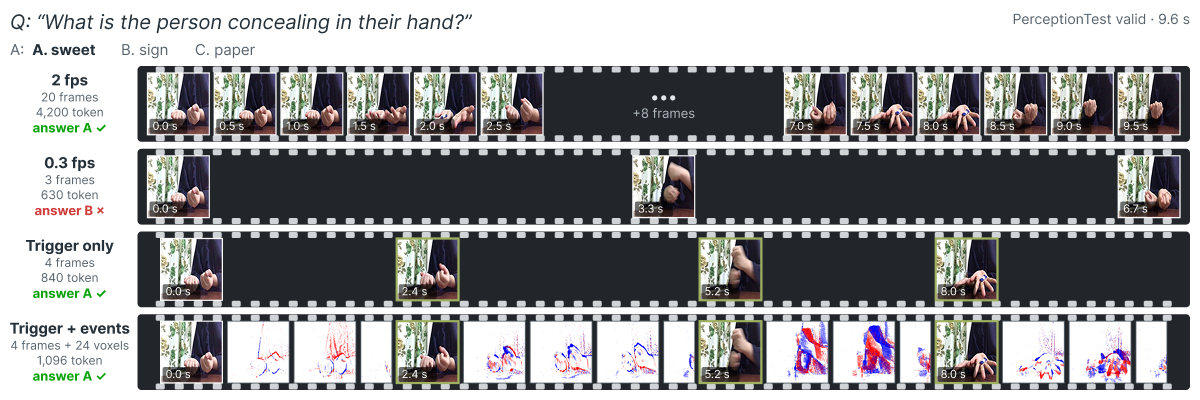}
    \includegraphics[width=\linewidth]{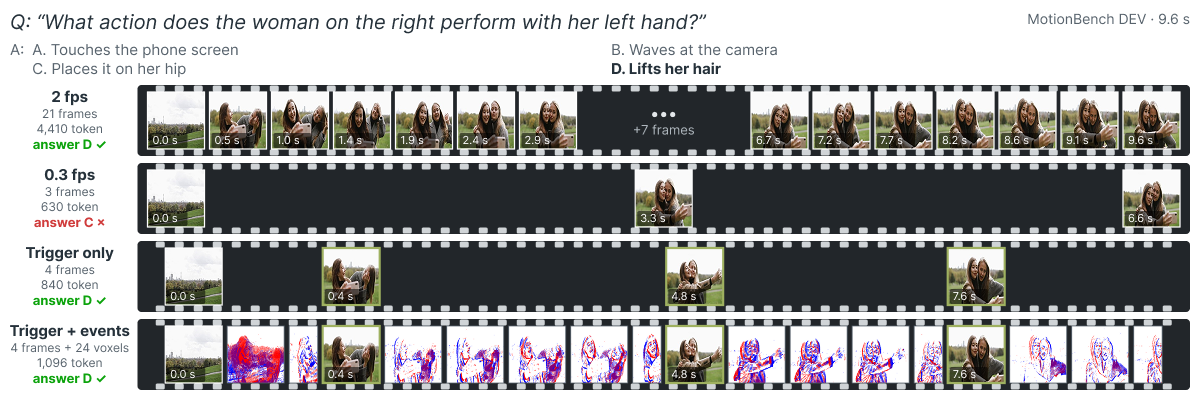}
    \caption{\textbf{Triggering selects informative keyframes.}
    On a PerceptionTest semantic question (top) and a MotionBench semantic question (bottom), 0.3 fps misses the
    key frames like the sweet in the hand and the woman lifting her hair, while the triggered keyframes capture them with fewer frames than 2fps.}
    \label{fig:sm-trigger-qual2}
    \vspace{-2mm}
\end{figure*}

\begin{figure*}[t]
    \centering
    \includegraphics[width=\linewidth]{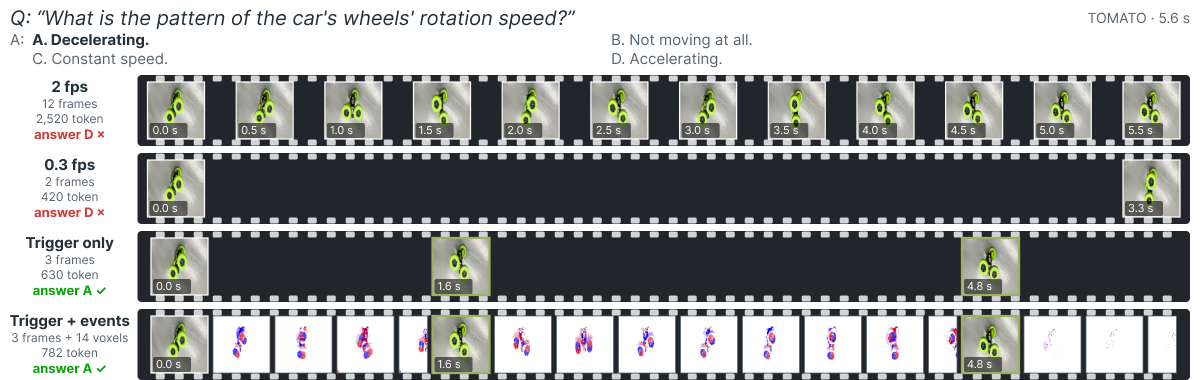}
    \includegraphics[width=\linewidth]{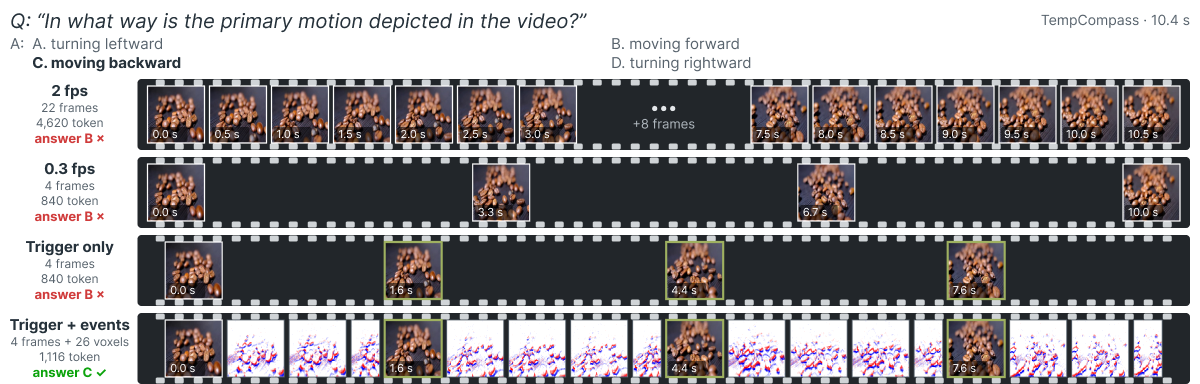}
    \caption{\textbf{Events capture motion between keyframes (simulated events).}
    On the TOMATO velocity question (top), dense 2\,fps RGB fails due to temporal aliasing across rotation cycles, while 0.3\,fps is too sparse to resolve the speed change; although triggered keyframes happen to answer correctly here, sparse static frames cannot reliably convey rotation speed, whereas event tokens explicitly expose the decelerating motion using 31\% of the 2\,fps token budget.
    On the TempCompass direction question (bottom), all RGB-only inputs fail, and only incorporating event tokens captures the dominant backward motion via consistent ON/OFF polarity edges.}
    \label{fig:sm-trigger-qual1}
    \vspace{-2mm}
\end{figure*}

\begin{figure*}[t]
    \centering
    \includegraphics[width=\linewidth]{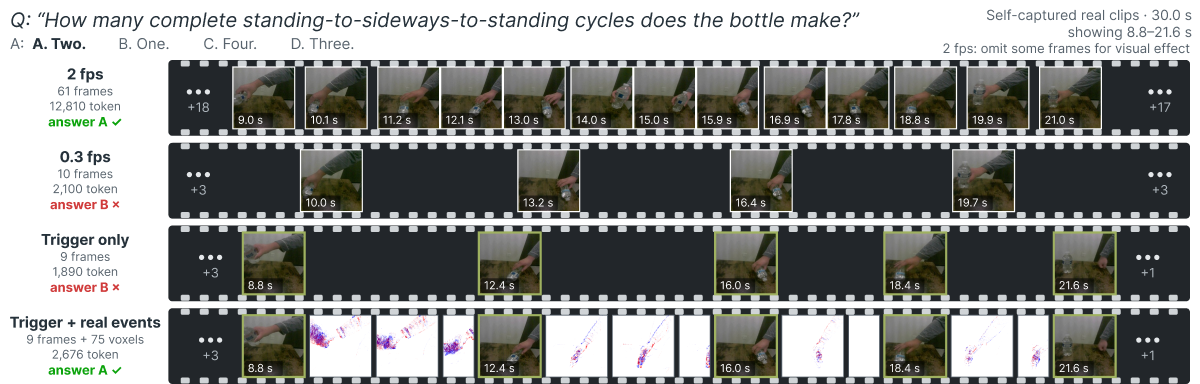}
    \includegraphics[width=\linewidth]{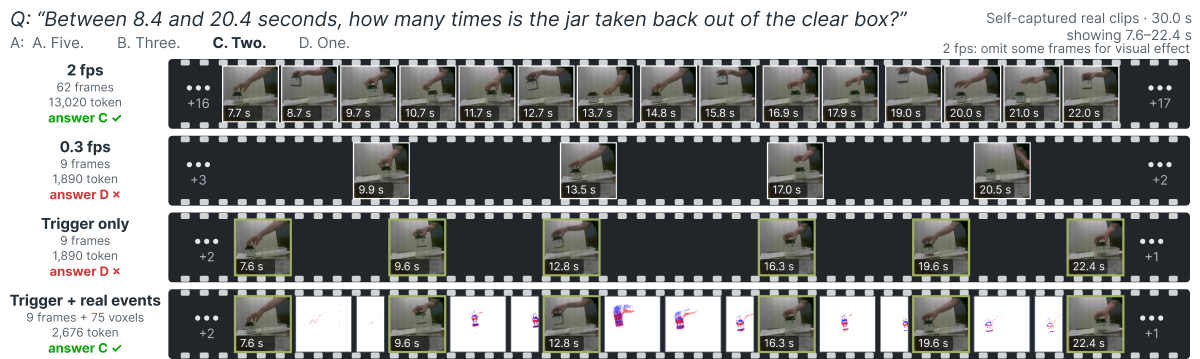}
    \caption{\textbf{Events capture motion between keyframes (real events).}
    On our self-captured real-event counting clips, sparse RGB inputs (0.3\,fps and trigger-only) miss rapid inter-frame transitions (bottle cycles at top and jar removals at bottom); supplementing them with real event tokens recovers these cues and matches 2\,fps accuracy with $\sim$21\% of the visual tokens.}
    \label{fig:sm-trigger-qual-real}
    \vspace{-2mm}
\end{figure*}

Figs.~\ref{fig:sm-trigger-qual2}, \ref{fig:sm-trigger-qual1}, and~\ref{fig:sm-trigger-qual-real} compare four input configurations on the same model family: dense uniform sampling at 2\,fps, sparse uniform sampling at 0.3\,fps, triggered keyframes only, and triggered keyframes with event tokens (ours).
These examples illustrate the complementary roles of the two components.

\textbf{Triggering decides \emph{when} to look}: in Fig.~\ref{fig:sm-trigger-qual2}, uniform 0.3\,fps sampling misses brief semantic cues---the concealed sweet in the person's hand (PerceptionTest) and the woman lifting her hair (MotionBench)---whereas triggered keyframes land directly on these informative moments and answer both correctly with $\sim$5$\times$ fewer frames than 2\,fps.

\textbf{Events describe \emph{what happens} in between}: in Figs.~\ref{fig:sm-trigger-qual1} and~\ref{fig:sm-trigger-qual-real}, sparse RGB inputs struggle whenever decisive motion occurs between keyframes, and even dense 2\,fps fails on velocity and motion-direction questions (Fig.~\ref{fig:sm-trigger-qual1}) due to temporal aliasing or ambiguous frame-to-frame appearance changes.
By encoding continuous inter-frame dynamics---including decelerating wheel rotation, directional ON/OFF polarity edges, and repeated object manipulations captured by a real event camera (Fig.~\ref{fig:sm-trigger-qual-real})---our model answers all four examples correctly using only \textbf{21--31\%} of the visual tokens required by 2\,fps.

\section{More Quantitative Results}
\label{sec:supp_quant}

Table~\ref{tab:category_breakdown} breaks down the results of
Table~\ref{tab:main_experiment} by the official question categories of each benchmark. Two observations stand out.
First, \textbf{the gain from event tokens concentrates on
motion-centric categories}: Camera Motion (+11.7), Visual Cues (+11.4),
Count (+10.6), Velocity \& Frequency (+9.0), and Direction (+8.7 on
TempCompass, +6.9 on TOMATO), all measured between the same triggered
RGB frames. Categories dominated by appearance, such as Semantics or
Motion-related Objects, change by less than one point, as the
keyframes already carry this information.
Second, at the overall level, our model \textbf{matches or exceeds the
2 fps RGB-tuned control on TempCompass (68.9 vs.\ 68.2) and TOMATO
(33.4 vs.\ 33.2) with only 26\% of its visual tokens}.

Sec.~\ref{sec:supp_limit} discusses the categories where events help less.
\begin{table*}[t]
\centering
\small
\setlength{\tabcolsep}{3.5pt}
\setlength{\fboxsep}{1.5pt}
\renewcommand{\arraystretch}{1.0}

\caption{\textbf{Accuracy by question category.}
Results of Table~\ref{tab:main_experiment} broken down by the official question categories of each benchmark.
RGB-tuned control: LLaVA-Video-7B fine-tuned on our data with RGB only,
at fixed 2, 1, or 0.3 fps. Ours: one checkpoint with triggered keyframes
(0.3 fps), without or with event tokens. Gray: gain from event tokens
(score rows) or share of the 2 fps tokens (token rows).
Shading: \colorbox{topfirst}{\textbf{1st}}, \colorbox{topsecond}{\underline{2nd}}, \colorbox{topthird}{3rd} per row.
Type: \emph{Motion} categories require dynamics across frames (\eg, direction, speed, counting, order); \emph{General} categories can be answered mostly from appearance (\eg, objects, semantics).
All scores use likelihood scoring; TimeBlind reports I\_Acc.
}
\label{tab:category_breakdown}

\begin{tabular}{l l c ccc cc}
\toprule
 & & & \multicolumn{3}{c}{\textbf{RGB-Tuned Control}} & \multicolumn{2}{c}{\textbf{Ours (Trigger 0.3 fps)}} \\
\cmidrule(lr){4-6} \cmidrule(lr){7-8}
\textbf{Benchmark} & \textbf{Question Category} & \textbf{Type} & \textbf{2 fps} & \textbf{1 fps} & \textbf{0.3 fps} & \textbf{RGB} & \textbf{RGB+Event} \\
\midrule
\multirow{8}{*}{\textbf{MotionBench DEV}} & Motion Recognition       & {\footnotesize Motion} & \cfirst{63.5} & \csecond{62.9} & 60.1 & \cthird{62.1}\dltbox & \cthird{62.1}\dlt{$\pm$0.0} \\
 & Motion-related Objects   & {\footnotesize General} & \cfirst{71.8} & \csecond{71.4} & 68.5 & \cthird{69.2}\dltbox & 68.5\dlt{$-$0.7} \\
 & Location-related Motion  & {\footnotesize Motion} & \cfirst{62.3} & \cthird{60.4} & 57.7 & 56.6\dltbox & \csecond{61.2}\dlt{$+$4.6} \\
 & Action Order             & {\footnotesize Motion} & \cfirst{42.9} & \csecond{42.3} & 41.3 & \cthird{41.7}\dltbox & 40.3\dlt{$-$1.4} \\
 & Repetition Count         & {\footnotesize Motion} & \cfirst{39.2} & 30.8 & 27.0 & \cthird{31.5}\dltbox & \csecond{34.5}\dlt{$+$3.0} \\
 & Camera Motion            & {\footnotesize Motion} & \csecond{54.5} & \cthird{54.0} & 51.7 & 46.5\dltbox & \cfirst{58.2}\dlt{$+$11.7} \\
\cmidrule(lr){2-8}
 & \textit{Overall}         & & \cfirst{58.8} & \cthird{57.2} & 54.7 & 55.4\dltbox & \csecond{57.3}\dlt{$+$1.9} \\
 & \textit{Avg.\ visual tokens} & & 3{,}613\tpct{100} & 1{,}833\tpct{51} & 628\tpct{17} & 761\tpct{21} & 1{,}033\tpct{29} \\
\midrule
\multirow{7}{*}{\makecell[l]{\textbf{TempCompass}\\{\footnotesize multiple choice}}} & Action                   & {\footnotesize General} & \csecond{97.0} & \cfirst{97.3} & \cthird{96.7} & 95.6\dltbox & 95.9\dlt{$+$0.3} \\
 & Speed                    & {\footnotesize Motion} & 47.0 & \cfirst{48.3} & 45.1 & \cthird{47.3}\dltbox & \csecond{47.9}\dlt{$+$0.6} \\
 & Direction                & {\footnotesize Motion} & \csecond{48.4} & \cthird{46.0} & 41.5 & 44.2\dltbox & \cfirst{52.8}\dlt{$+$8.7} \\
 & Order                    & {\footnotesize Motion} & \cfirst{73.8} & \csecond{72.2} & 66.9 & 67.2\dltbox & \cthird{69.5}\dlt{$+$2.3} \\
 & Attribute Change         & {\footnotesize Motion} & \csecond{75.0} & \cthird{74.0} & 64.2 & 73.3\dltbox & \cfirst{78.1}\dlt{$+$4.9} \\
\cmidrule(lr){2-8}
 & \textit{Overall}         & & \csecond{68.2} & \cthird{67.5} & 63.0 & 65.5\dltbox & \cfirst{68.9}\dlt{$+$3.4} \\
 & \textit{Avg.\ visual tokens} & & 5{,}191\tpct{100} & 2{,}597\tpct{50} & 865\tpct{17} & 970\tpct{19} & 1{,}360\tpct{26} \\
\midrule
\multirow{5}{*}{\makecell[l]{\textbf{TimeBlind}\\{\footnotesize I\_Acc}}} & Event                    & {\footnotesize Motion} & \cfirst{29.9} & \cthird{24.9} & 10.0 & 24.4\dltbox & \cfirst{29.9}\dlt{$+$5.5} \\
 & Event Attribute          & {\footnotesize Motion} & \csecond{6.9} & \cthird{4.9} & 2.9 & 4.4\dltbox & \cfirst{9.8}\dlt{$+$5.4} \\
 & Structural Event Logic   & {\footnotesize Motion} & \cfirst{10.8} & \cthird{6.2} & 3.6 & 4.6\dltbox & \csecond{6.7}\dlt{$+$2.1} \\
\cmidrule(lr){2-8}
 & \textit{Overall}         & & \csecond{15.0} & \cthird{12.0} & 5.5 & 11.2\dltbox & \cfirst{15.5}\dlt{$+$4.3} \\
 & \textit{Avg.\ visual tokens} & & 3{,}722\tpct{100} & 1{,}913\tpct{51} & 648\tpct{17} & 764\tpct{21} & 1{,}044\tpct{28} \\
\midrule
\multirow{8}{*}{\textbf{TOMATO}} & Count                    & {\footnotesize Motion} & \cfirst{37.7} & \cthird{31.8} & 28.1 & 24.3\dltbox & \csecond{34.9}\dlt{$+$10.6} \\
 & Direction                & {\footnotesize Motion} & \cfirst{28.8} & \csecond{27.5} & 21.1 & 20.6\dltbox & \csecond{27.5}\dlt{$+$6.9} \\
 & Rotation                 & {\footnotesize Motion} & \csecond{30.4} & \cfirst{30.8} & \cthird{29.4} & 28.0\dltbox & 26.6\dlt{$-$1.4} \\
 & Shape \& Trend           & {\footnotesize Motion} & \cthird{33.2} & 31.4 & 29.1 & \csecond{36.3}\dltbox & \cfirst{37.2}\dlt{$+$0.9} \\
 & Velocity \& Frequency    & {\footnotesize Motion} & \cthird{33.8} & \csecond{35.7} & \cthird{33.8} & 30.0\dltbox & \cfirst{39.0}\dlt{$+$9.0} \\
 & Visual Cues              & {\footnotesize Motion} & \csecond{48.6} & \csecond{48.6} & 44.3 & 47.1\dltbox & \cfirst{58.6}\dlt{$+$11.4} \\
\cmidrule(lr){2-8}
 & \textit{Overall}         & & \csecond{33.2} & \cthird{31.7} & 28.2 & 27.7\dltbox & \cfirst{33.4}\dlt{$+$5.7} \\
 & \textit{Avg.\ visual tokens} & & 3{,}855\tpct{100} & 1{,}971\tpct{51} & 654\tpct{17} & 719\tpct{19} & 1{,}007\tpct{26} \\
\midrule
\multirow{6}{*}{\makecell[l]{\textbf{PerceptionTest}\\{\footnotesize valid, multiple choice}}} & Physics                  & {\footnotesize Motion} & \cfirst{65.1} & \cthird{63.9} & 61.2 & 60.6\dltbox & \csecond{64.9}\dlt{$+$4.3} \\
 & Semantics                & {\footnotesize General} & \cfirst{80.9} & \csecond{80.4} & 78.4 & \cthird{79.5}\dltbox & 78.6\dlt{$-$0.9} \\
 & Abstraction              & {\footnotesize General} & \cfirst{58.9} & \csecond{58.2} & 54.5 & 54.6\dltbox & \cthird{56.6}\dlt{$+$1.9} \\
 & Memory                   & {\footnotesize General} & \cfirst{59.5} & \csecond{56.4} & 49.5 & 51.3\dltbox & \cthird{54.2}\dlt{$+$2.8} \\
\cmidrule(lr){2-8}
 & \textit{Overall}         & & \cfirst{67.9} & \csecond{67.0} & 64.0 & 64.2\dltbox & \cthird{66.2}\dlt{$+$2.0} \\
 & \textit{Avg.\ visual tokens} & & 10{,}036\tpct{100} & 5{,}071\tpct{51} & 1{,}599\tpct{16} & 1{,}698\tpct{17} & 2{,}477\tpct{25} \\
\midrule
\multirow{5}{*}{\makecell[l]{\textbf{NExT-QA}\\{\footnotesize multiple choice}}} & Causal                   & {\footnotesize General} & \csecond{81.4} & \cfirst{81.7} & 80.3 & \cthird{80.9}\dltbox & \cthird{80.9}\dlt{$+$0.1} \\
 & Temporal                 & {\footnotesize Motion} & \cfirst{80.1} & \csecond{79.3} & \cthird{78.1} & 77.7\dltbox & 77.6\dlt{$-$0.1} \\
 & Descriptive              & {\footnotesize General} & \csecond{86.9} & \cfirst{87.0} & 85.1 & 85.6\dltbox & \cthird{86.1}\dlt{$+$0.5} \\
\cmidrule(lr){2-8}
 & \textit{Overall}         & & \cfirst{81.9} & \csecond{81.8} & 80.4 & 80.7\dltbox & \cthird{80.8}\dlt{$+$0.1} \\
 & \textit{Avg.\ visual tokens} & & 15{,}524\tpct{100} & 8{,}489\tpct{55} & 2{,}629\tpct{17} & 2{,}773\tpct{18} & 4{,}095\tpct{26} \\
\bottomrule
\end{tabular}
\end{table*}

\section{Failure Cases and Limitations}
\label{sec:supp_limit}

\begin{figure*}[t]
    \centering
    \includegraphics[width=1\linewidth]{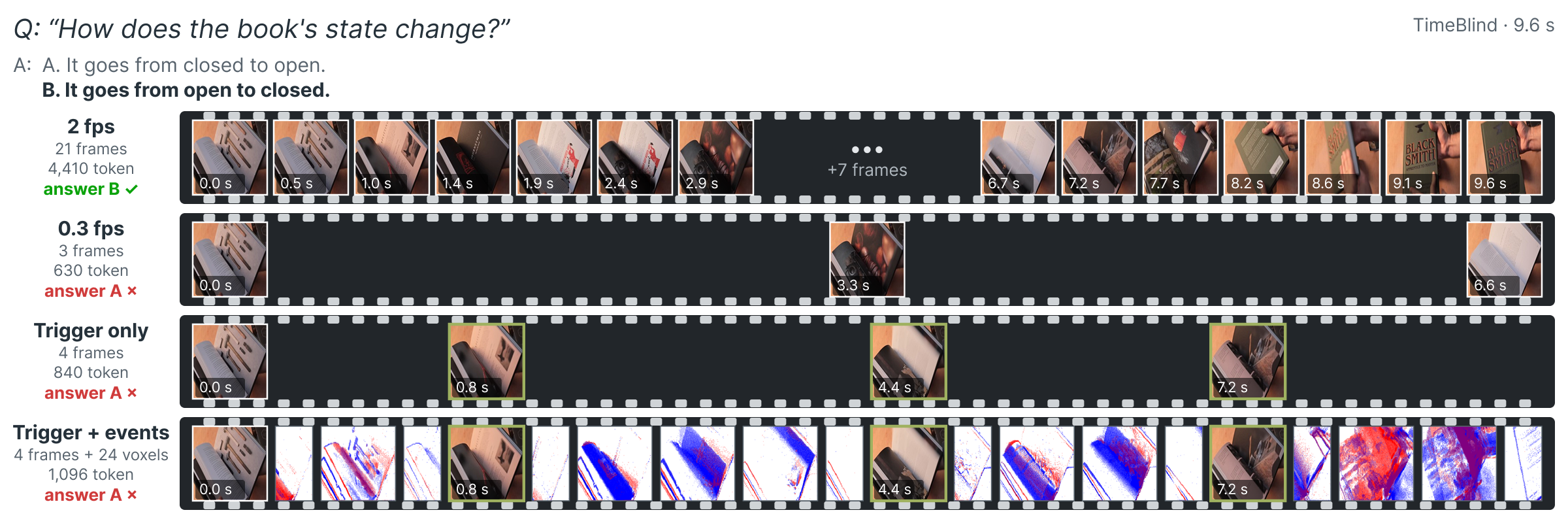}
    \includegraphics[width=1\linewidth]{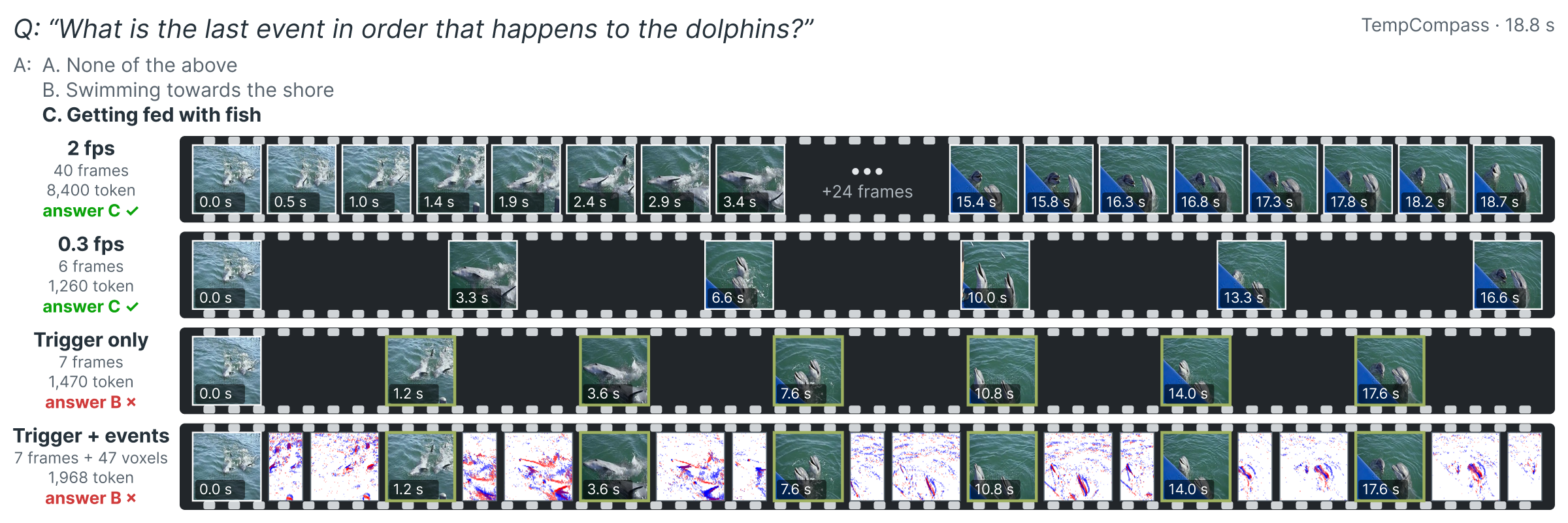}
    \includegraphics[width=1\linewidth]{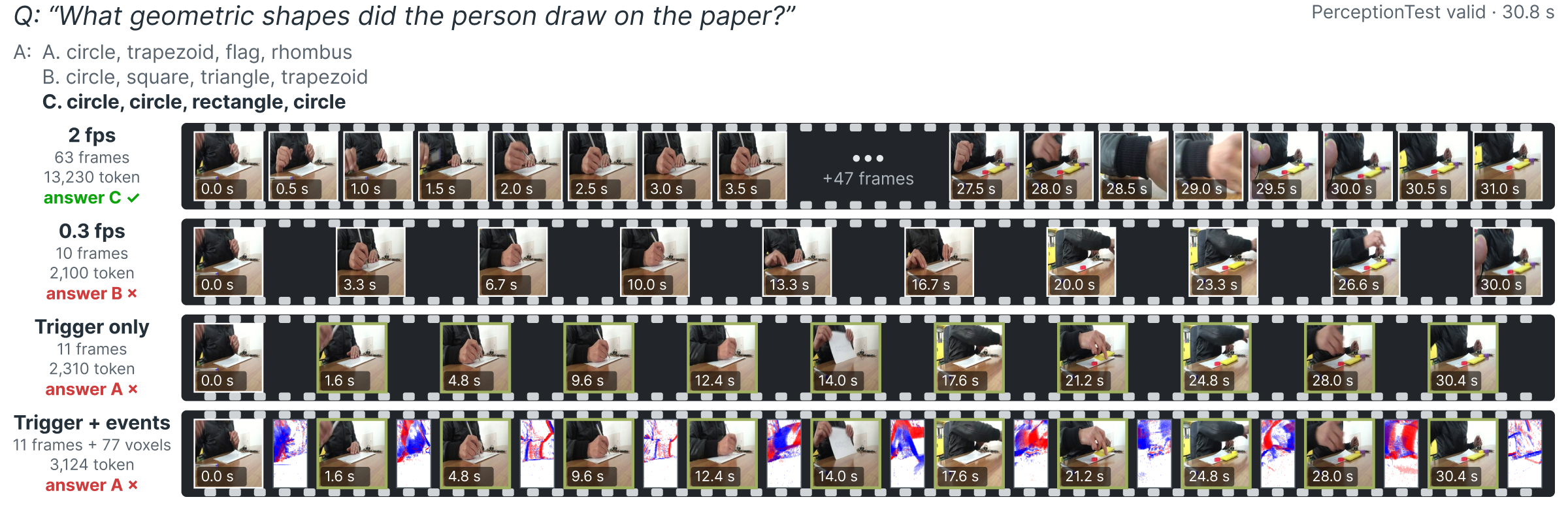}
    
    \caption{\textbf{Failure cases.} On TimeBlind (row 1), both 0.3 fps and our triggered RGB miss the final closed-book frame after 7.2 s, leaving motion events alone unable to disambiguate the semantics of end state. On TempCompass (row 2), our global trigger prioritizes large dolphin movements and misses the brief, low-salience fish-feeding moment (14.0 s--17.6 s). On PerceptionTest (row 3), all methods except 2\,fps miss the fine-grained geometric shapes drawn on paper, as sparse RGB skips intermediate strokes and coarse 9-token event voxels lack the spatial resolution to trace subtle pen trajectories.}
    \label{fig:sm-failure}
    \vspace{-2mm}
\end{figure*}

\paragraph{Fine-grained motion.}
Our results support the premise that events add useful information for
most motion categories (Table~\ref{tab:category_breakdown}). On some
fine-grained motion, however, the gain is small or slightly negative,
\eg, Motion Recognition ($+$0.0), Rotation ($-$1.4), and Action Order ($-$1.4).
For example, in the PerceptionTest 
case (Fig.~\ref{fig:sm-failure}, row~3), sparse RGB skips intermediate strokes while coarse event tokens lack the spatial resolution to trace fine pen trajectories and distinguish the drawn shapes. Resolving such subtle motion and spatial detail calls for further study.

\paragraph{Trigger errors.}
The trigger can miss brief, low-salience cues or fire on near-static
content. In Fig.~\ref{fig:sm-failure}, it skips the closed-book
frame under the frame budget (row~1) and overlooks the small
fish-feeding cue (row~2). In Fig.~\ref{fig:trigger_real}, both event sources miss the hand motion at 12.2\,s, and real-sensor noise adds a trigger in the near-static opening. When a keyframe is
missed, the VLM sees that interval only through event tokens, which
carry motion but not appearance.

\paragraph{Simulation-to-real gap.}
All training events are simulated with v2e, and our evaluation on real
events is limited to self-captured clips (Figs.~\ref{fig:trigger_real}
and~\ref{fig:sm-trigger-qual-real}). A larger paired RGB--event benchmark
would better quantify this gap.

\end{document}